\PassOptionsToPackage{sort&compress}{natbib} % compress numeric citations, e.g. [1-3]; natbib is loaded by the jmlr class
\documentclass[preprint]{static/l4dc2027}
\setcitestyle{numbers,square,comma} % numeric citations; overrides the class's author-year \bibpunct
\RestyleAlgo{ruled}               % = option "ruled"
\SetAlgoVlined                    % = option "vlined"
\LinesNumbered                    % = option "linesnumbered"
\SetKwInput{KwRequire}{Require}
\SetAlCapSkip{0.4em}
\SetArgSty{textnormal}
\DontPrintSemicolon
\SetKwComment{Comment}{$\triangleright$\ }{}
\SetCommentSty{textnormal}

\usepackage[german, main=english]{babel}
\usepackage[autostyle]{csquotes}

\usepackage{amsmath}
\usepackage{amssymb} \usepackage{mathtools} \usepackage{bm} \usepackage{dsfont} 
\usepackage[acronym]{glossaries-extra}   \GlsXtrEnableEntryUnitCounting      {abbreviation}    {1}    {document}  
\glsdisablehyper    
\usepackage{booktabs,bigstrut,rotating}

\usepackage{multirow}   \usepackage{makecell}

\newcommand{\cmark}{\textcolor[RGB]{0,0,0}{\scalebox{1.2}{\ding{51}}}}%
\newcommand{\cmarkg}{\textcolor[RGB]{0,120,0}{\scalebox{1.2}{\ding{51}}}}%

\newcommand{\stack}[1]{ \shortstack{#1}}

\usepackage[capitalize,noabbrev,english]{cleveref}

\usepackage{xcolor}
\definecolor{imes-orange}{HTML}{E77B29}
\definecolor{imes-blue}{HTML}{00509B}
\definecolor{imes-green}{HTML}{C8D317}
\usepackage{enumitem}   \usepackage{xspace}     
\usepackage{siunitx}

\graphicspath{ {img/} }
\usepackage[
     format=plain,           labelformat=simple,      labelsep=period,      textformat=simple,           labelfont=footnotesize,sl,      textfont=footnotesize,      ]{caption}
\usepackage{graphicx}
\usepackage{subcaption}
\usepackage{multirow}   \usepackage{makecell}   \usepackage{booktabs}   

\usepackage{pgfplots}
\pgfplotsset{width=10cm,compat=1.8}
\usepgfplotslibrary{groupplots, statistics, fillbetween}
\usetikzlibrary{calc, spy, decorations.markings}

\usepgfplotslibrary{external}
\usepackage[nolist, nohyperlinks, printonlyused, withpage, smaller]{acronym}
\usepackage[toc]{appendix}
\usepackage{minitoc}  % IF you are using ICML 
\usepackage{wrapfig}
\usepackage{pifont}
\usepackage{rotating}
\usepackage{import}
\usepackage{todonotes}
\usepackage{tablefootnote} % must come after rotating
\newtheorem{assumption}{Assumption}

\makeatletter
\let\lemma\@undefined       \let\endlemma\@undefined
\let\proposition\@undefined \let\endproposition\@undefined
\let\remark\@undefined      \let\endremark\@undefined
\makeatother
\newtheorem{lemma}{Lemma}
\newtheorem{proposition}{Proposition}
\newtheorem{remark}{Remark}

\title[Bayesian Hamiltonian Neural Networks]{Bayesian Hamiltonian Neural Networks \\ for Scalable Probabilistic Dynamics Learning}
\usepackage{times}
\author{%
    \Name{Matthis R. Vosberg}$^1$ \Email{matthis.vosberg@stud.uni-hannover.de}\\
	\Name{Niklas {Wahlstr{\"o}m}}$^2$ \Email{niklas.wahlstrom@it.uu.se}\\
	\Name{Thomas B. Sch{\"o}n}$^2$ \Email{thomas.schon@uu.se}\\
    \Name{Matthias A. M{\"u}ller}$^{3,4}$ \Email{mueller@irt.uni-hannover.de}\\
	\Name{Thomas Seel}$^{1,4}$ \Email{thomas.seel@imes.uni-hannover.de}\\
	\Name{Jan-Hendrik Ewering}$^{1}$ \Email{jan-hendrik.ewering@imes.uni-hannover.de}%
	\AND
	\addr $^1$Leibniz University Hannover, Institute of Mechatronic Systems, 30823 Garbsen, Germany\\
	\addr $^2$Uppsala University, 751 05 Uppsala, Sweden\\
    \addr $^3$Leibniz University Hannover, Institute of Automatic Control, 30167 Hannover, Germany\\
    \addr $^4$L3S Research Center, Leibniz University Hannover, Germany
}

\begin{document}
\doparttoc            % minitoc: collect entries for per-part TOCs (needed for \parttoc in the appendix)
\faketableofcontents  % minitoc needs a (here invisible) main TOC to build the part TOCs from
% !TEX encoding = UTF-8 Unicode
% !TEX spellcheck = en_US
% !TEX root = ../neurips_2025.tex

\begin{acronym}
	% =====================================================================
	% Thesis core: Bayesian Hamiltonian Neural Networks
	% =====================================================================
	\acro{bhnn}[B-HNN]{Bayesian Hamiltonian Neural Network}
	\acroplural{bhnn}[B-HNNs]{Bayesian Hamiltonian Neural Networks}
	\acro{bphnn}[B-HNN]{Bayesian Hamiltonian Neural Network}
	\acroplural{bphnn}[B-pHNNs]{Bayesian port-Hamiltonian Neural Networks}
	\acro{hnn}[HNN]{Hamiltonian Neural Network}
	\acroplural{hnn}[HNNs]{Hamiltonian Neural Networks}
	\acro{phnn}[pHNN]{port-Hamiltonian Neural Network}
	\acroplural{phnn}[pHNNs]{port-Hamiltonian Neural Networks}
	\acro{vbll}[VBLL]{Variational Bayesian Last Layer}
	\acroplural{vbll}[VBLLs]{Variational Bayesian Last Layers}
	\acro{vbllnn}[VBLL-NN]{Variational Bayesian Last Layer Neural Network}
	\acroplural{vbllnn}[VBLL-NNs]{Variational Bayesian Last Layer Neural Networks}
	\acro{bll}[BLL]{Bayesian Last Layer}
	\acroplural{bll}[BLLs]{Bayesian Last Layers}
	\acro{blr}[BLR]{Bayesian Linear Regression}
	\acro{uq}[UQ]{Uncertainty Quantification}
	\acro{phs}[PHS]{Port-Hamiltonian System}
	\acroplural{phs}[PHSs]{Port-Hamiltonian Systems}
	\acro{gpphs}[GP-PHS]{Gaussian Process Port-Hamiltonian System}
	\acroplural{gpphs}[GP-PHSs]{Gaussian Process Port-Hamiltonian Systems}

	% Bayesian inference and training
	\acro{elbo}[ELBO]{Evidence Lower Bound}
	\acro{kl}[KL]{Kullback--Leibler}
	\acro{vi}[VI]{Variational Inference}
	\acro{em}[EM]{Expectation Maximization}
	\acro{mle}[MLE]{Maximum Likelihood Estimate}
	\acro{map}[MAP]{Maximum a Posteriori}
	\acro{sgd}[SGD]{Stochastic Gradient Descent}
	\acro{iid}[i.i.d.]{independent and identically distributed}
	\acro{spd}[SPD]{Symmetric Positive Definite}
	\acro{pdf}[PDF]{Probability Density Function}
	\acro{ad}[AD]{Automatic Differentiation}
	\acro{jvp}[JVP]{Jacobian-Vector Product}
	\acroplural{jvp}[JVPs]{Jacobian-Vector Products}
	\acro{vjp}[VJP]{Vector-Jacobian Product}
	\acroplural{vjp}[VJPs]{Vector-Jacobian Products}

	% Gaussian process baseline
	\acro{gp}[GP]{Gaussian Process}
	\acroplural{gp}[GPs]{Gaussian Processes}
	\acro{se}[SE]{Squared Exponential}
	\acro{ard}[ARD]{Automatic Relevance Determination}
	\acro{rbf}[RBF]{Radial Basis Function}
	\acro{rkhs}[RKHS]{Reproducing Kernel Hilbert Space}
	\acroplural{rkhs}[RKHSs]{Reproducing Kernel Hilbert Spaces}
	\acro{lgp}[LGP]{Lagrangian Gaussian Process}
	\acroplural{lgp}[LGPs]{Lagrangian Gaussian Processes}
	\acro{hgp}[HGP]{Hamiltonian Gaussian Process}
	\acroplural{hgp}[HGPs]{Hamiltonian Gaussian Processes}

	% Evaluation metrics
	\acro{mse}[MSE]{Mean Squared Error}
	\acro{nmse}[NMSE]{Normalized Mean Squared Error}
    \acro{nrmse}[NRMSE]{Normalized Root Mean Squared Error}
	\acro{rmse}[RMSE]{Root Mean Squared Error}
	\acro{wrmse}[wRMSE]{weighted \acl{rmse}}
	\acro{nll}[NLL]{Negative Log-Likelihood}
	\acro{nlml}[NLML]{Negative Log Marginal Likelihood}

	% =====================================================================
	% Neural networks and related work
	% =====================================================================
	\acro{ml}[ML]{Machine Learning}
	\acro{nn}[NN]{Neural Network}
	\acroplural{nn}[NNs]{Neural Networks}
	\acro{mlp}[MLP]{Multilayer Perceptron}
	\acroplural{mlp}[MLPs]{Multilayer Perceptrons}
	\acro{bnn}[BNN]{Bayesian Neural Network}
	\acroplural{bnn}[BNNs]{Bayesian Neural Networks}
	\acro{ffnn}[FFNN]{Feedforward Neural Network}
	\acroplural{ffnn}[FFNNs]{Feedforward Neural Networks}
	\acro{pinn}[PINN]{Physics-Informed Neural Network}
	\acroplural{pinn}[PINNs]{Physics-Informed Neural Networks}
	\acro{lnn}[LNN]{Lagrangian Neural Network}
	\acroplural{lnn}[LNNs]{Lagrangian Neural Networks}
	\acro{node}[{Neural} ODE]{Neural Ordinary Differential Equation}
	\acroplural{node}[{Neural} ODEs]{Neural Ordinary Differential Equations}
	\acro{rnn}[RNN]{Recurrent Neural Network}
	\acroplural{rnn}[RNNs]{Recurrent Neural Networks}
	\acro{narx}[NARX-NN]{Nonlinear Autoregressive Exogenous Neural Network}
	\acroplural{narx}[NARX-NNs]{Nonlinear Autoregressive Exogenous Neural Networks}
	\acro{gru}[GRU]{Gated Recurrent Unit}
	\acroplural{gru}[GRUs]{Gated Recurrent Units}
	\acro{lstm}[LSTM]{Long Short-Term Memory}
	\acro{rbfnn}[RBF-NN]{Radial Basis Function Neural Network}
	\acroplural{rbfnn}[RBF-NNs]{Radial Basis Function Neural Networks}
	\acro{knn}[$K$NN]{$K$-Nearest-Neighbors}
	\acro{lwpr}[LWPR]{Locally Weighted Projection Regression}
	\acro{svm}[SVM]{Support Vector Machine}
	\acro{gmm}[GMM]{Gaussian Mixture Model}
	\acroplural{gmm}[GMMs]{Gaussian Mixture Models}
	\acro{pca}[PCA]{Principal Component Analysis}
	\acro{rl}[RL]{Reinforcement Learning}
	\acro{daoc}[DAOC]{Direct Adaptive Optimal Control}
	\acro{llm}[LLM]{Large Language Model}
	\acroplural{llm}[LLMs]{Large Language Models}
	\acro{rope}[RoPE]{Rotary Position Embedding}
	\acro{gfe}[GFE]{Gaussian Fourier Embedding}

	% =====================================================================
	% Mathematics and modelling
	% =====================================================================
	\acro{ode}[ODE]{Ordinary Differential Equation}
	\acroplural{ode}[ODEs]{Ordinary Differential Equations}
	\acro{pde}[PDE]{Partial Differential Equation}
	\acro{sde}[SDE]{Stochastic Differential Equation}
	\acroplural{sde}[SDEs]{Stochastic Differential Equations}
	\acro{eom}[EOM]{Equations of Motion}
	\acro{dof}[DOF]{Degree of Freedom}
	\acroplural{dof}[DOFs]{Degrees of Freedom}
	\acro{svd}[SVD]{Singular Value Decomposition}
	\acro{pso}[PSO]{Particle Swarm Optimization}
	\acro{sqp}[SQP]{Sequential Quadratic Programming}
	\acro{lti}[LTI]{Linear Time-Invariant}
	\acro{ltv}[LTV]{Linear Time-Variant}
	\acro{siso}[SISO]{Single Input Single Output}
	\acro{mimo}[MIMO]{Multiple Input Multiple Output}
	\acro{mbs}[MBS]{Multi-Body Simulation}
	\acro{cog}[COG]{Center of Gravity}
	\acro{cf}[CF]{Coordinate Frame}
	\acroplural{cf}[CFs]{Coordinate Frames}
	\acro{psd}[PSD]{Power Spectral Density}
	\acroplural{psd}[PSDs]{Power Spectral Densities}
	\acro{mftm}[MFTM]{Magic Formula Tire Model}

	% =====================================================================
	% Monte Carlo, filtering and simulation-based inference
	% =====================================================================
	\acro{mcmc}[MCMC]{Markov Chain Monte Carlo}
	\acro{mh}[MH]{Metropolis--Hastings}
	\acro{is}[IS]{Importance Sampling}
	\acro{smc}[SMC]{Sequential Monte Carlo}
	\acro{csmc}[cSMC]{conditional \acl{smc}}
	\acro{pf}[PF]{Particle Filter}
	\acro{rbpf}[RBPF]{Rao-Blackwellized Particle Filter}
	\acro{ps}[PS]{Particle Smoother}
	\acro{pmcmc}[PMCMC]{Particle Markov Chain Monte Carlo}
	\acro{pg}[PG]{Particle Gibbs}
	\acro{pgas}[PGAS]{Particle Gibbs with Ancestor Sampling}
	\acro{mpgas}[mPGAS]{marginalized Particle Gibbs with Ancestor Sampling}
	\acro{hmm}[HMM]{Hidden Markov Model}
	\acro{sbi}[SBI]{Simulation-Based Inference}
	\acro{npe}[NPE]{Neural Posterior Estimation}
	\acro{nle}[NLE]{Neural Likelihood Estimation}
	\acro{nre}[NRE]{Neural Ratio Estimation}
	\acro{abc}[ABC]{Approximate Bayesian Computation}
	\acro{npse}[NPSE]{Neural Posterior Score Estimation}
	\acro{dps}[DPS]{Diffusion Posterior Sampling}
	\acro{kf}[KF]{Kalman Filter}
	\acro{ekf}[EKF]{Extended Kalman Filter}
	\acro{nekf}[NEKF]{Neural Extended Kalman Filter}
	\acro{ukf}[UKF]{Unscented Kalman Filter}
	\acro{mhe}[MHE]{Moving Horizon Estimation}
	\acro{rpe}[RPE]{Recursive Predictive Error}
	\acro{rls}[RLS]{Recursive Least Squares}
	\acro{slam}[SLAM]{Simultaneous Localization and Mapping}

	% =====================================================================
	% Control
	% =====================================================================
	\acro{mpc}[MPC]{Model Predictive Control}
	\acro{nmpc}[NMPC]{Nonlinear Model Predictive Control}
	\acro{lmpc}[LMPC]{Learning Model Predictive Control}
	\acro{ltvmpc}[LTV-MPC]{\acl{ltv} Model Predictive Control}
	\acro{ndi}[NDI]{Nonlinear Dynamic Inversion}
	\acro{rc}[RC]{Repetitive Control}
	\acro{ilc}[ILC]{Iterative Learning Control}
	\acro{ddilc}[DD-ILC]{Data-Driven Iterative Learning Control}
	\acro{dilc}[DILC]{Dual Iterative Learning Control}
	\acro{noilc}[NO-ILC]{Norm-Optimal Iterative Learning Control}
	\acro{gilc}[G-ILC]{Gradient Iterative Learning Control}
	\acro{ili}[ILI]{Iterative Learning Identification}
	\acro{iml}[IML]{Iterative Model Learning}
	\acro{ac}[AC]{Adhesion Control}
	\acro{esc}[ESC]{Electronic Stability Control}
	\acro{ass}[ASS]{Active Suspension System}
	\acro{trc}[TRC]{Traction Control}
	\acro{abs}[ABS]{Anti-Lock Brake System}
	\acro{gcc}[GCC]{Global Chassis Control}
	\acro{ebs}[EBS]{Electronic Braking System}
	\acro{adas}[ADAS]{Advanced Driver Assistance Systems}
	\acro{cm}[CM]{Condition Monitoring}
	\acro{hil}[HiL]{Hardware-in-the-Loop}

	% =====================================================================
	% Applications, institutions, software
	% =====================================================================
	\acro{emps}[EMPS]{Electro-Mechanical Positioning System}
	\acro{twipr}[TWIPR]{Three-Wheeled Inverted Pendulum Robot}
	\acro{bilbo}[BILBO]{Balancing Intelligent Learning roBOt}
	\acro{tlr}[TLR]{Two-Link Robot}
	\acro{res}[RES]{Renewable Energy Sources}
	\acro{pkw}[PKW]{Personenkraftwagen}
	\acro{irw}[IRW]{Independently Rotating Wheels}
	\acro{dirw}[DIRW]{Driven \acl{irw}}
	\acro{imes}[imes]{Institute of Mechatronic Systems}
	\acro{db}[DB]{Deutsche Bahn}
	\acro{ice}[ICE]{Intercity-Express}
	\acro{fmi}[FMI]{Functional Mock-up Interface}
	\acro{fmu}[FMU]{Functional Mock-up Unit}
	\acro{doi}[DOI]{Digital Object Identifier}
	\acro{luis}[LUIS]{Leibniz Universit\"at IT Services}
	\acro{ra}[RA]{Research Area}
	\acroplural{ra}[RAs]{Research Areas}
	\acro{wp}[WP]{Work Package}
	\acroplural{wp}[WPs]{Work Packages}
	\acro{fb}[FB]{Forschungsbereich}
	\acroplural{fb}[FB]{Forschungsbereiche}
	\acro{ap}[AP]{Arbeitspaket}
	\acroplural{ap}[AP]{Arbeitspakete}
	\acro{abb}[Abb.]{Abbildung}
\end{acronym}

%% Method name
\newcommand{\methodname}{JEDI}
\newcommand{\methodnamelong}{Joint state--parameter Estimation via Diffusion}

%% Notation
\newcommand{\qvec}[1]{\mathbf{#1}}
\newcommand{\qmat}[1]{\mathbf{#1}}
\newcommand{\idx}[1]{_{\mathrm{#1}}}

%% Sets of numbers
\newcommand{\qRealNumbers}{\mathbb{R}}
\newcommand{\qPositiveRealNumbers}{\mathbb{R}_{\geq 0}}
\newcommand{\qNaturalNumbersZero}{\mathbb{N}_{\geq 0}}
\newcommand{\qNaturalNumbersPos}{\mathbb{N}_{>0}}
\newcommand{\qNaturalNumbers}{\mathbb{N}}
\newcommand{\foralljinN}{\forall j \in \qNaturalNumbersZero, \quad}
\newcommand{\foralljgeqN}{\forall j \in \qNaturalNumbersPos, \quad}
\newcommand{\qBLT}{\mathcal{T}^{\mathrm{BLT}}}
\newcommand{\qNormal}{\mathcal{N}}

\newcommand\invChi{\mathop{\mbox{Scale-inv-$\chi^2$}}}

%% Vectors
\newcommand{\qa}{\qvec{a}}
\newcommand{\qb}{\qvec{b}}
\newcommand{\qd}{\qvec{d}}
\newcommand{\qe}{\qvec{e}}
\newcommand{\qf}{\qvec{f}}
\newcommand{\qg}{\qvec{g}}
\newcommand{\qh}{\qvec{h}}
\newcommand{\qi}{\qvec{i}}
\newcommand{\qj}{\qvec{j}}
\newcommand{\qk}{\qvec{k}}
\newcommand{\ql}{\qvec{l}}
\newcommand{\qm}{\qvec{m}}
\newcommand{\qn}{\qvec{n}}
\newcommand{\qo}{\qvec{o}}
\newcommand{\qp}{\qvec{p}}
\newcommand{\qr}{\qvec{r}}
\newcommand{\qs}{\qvec{s}}
\newcommand{\qt}{\qvec{t}}
\newcommand{\qu}{\qvec{u}}
\newcommand{\qv}{\qvec{v}}
\newcommand{\qw}{\qvec{w}}
\newcommand{\qx}{\qvec{x}}
\newcommand{\qy}{\qvec{y}}
\newcommand{\qz}{\qvec{z}}
\newcommand{\qem}{\qvec{e}^{\mathrm{m}}}

%% Matrices
\newcommand{\qA}{\qvec{A}}
\newcommand{\qB}{\qvec{B}}
\newcommand{\qC}{\qvec{C}}
\newcommand{\qD}{\qvec{D}}
\newcommand{\qE}{\qvec{E}}
\newcommand{\qF}{\qvec{F}}
\newcommand{\qG}{\qvec{G}}
\newcommand{\qH}{\qvec{H}}
\newcommand{\qI}{\qvec{I}}
\newcommand{\qJ}{\qvec{J}}
\newcommand{\qK}{\qvec{K}}
\newcommand{\qL}{\qvec{L}}
\newcommand{\qM}{\qvec{M}}
\newcommand{\qN}{\qvec{N}}
\newcommand{\qO}{\qvec{O}}
\newcommand{\qP}{\qvec{P}}
\newcommand{\qQ}{\qvec{Q}}
\newcommand{\qR}{\qvec{R}}
\newcommand{\qS}{\qvec{S}}
\newcommand{\qT}{\qvec{T}}
\newcommand{\qU}{\qvec{U}}
\newcommand{\qV}{\qvec{V}}
\newcommand{\qW}{\qvec{W}}
\newcommand{\qX}{\qvec{X}}
\newcommand{\qY}{\qvec{Y}}
\newcommand{\qZ}{\qvec{Z}}

%% Additional vectors
\newcommand{\quv}{\bar{\qu}}
\newcommand{\qyv}{\bar{\qy}}
\newcommand{\qxv}{\bar{\qx}}
\newcommand{\qZero}{\qvec{0}}
\newcommand{\qdu}{\boldsymbol{\Delta}\qu}
\newcommand{\qdy}{\boldsymbol{\Delta}\qy}
\newcommand{\qep}{\hat{\qe}}
\newcommand{\qyp}{\hat{\qy}}

%% IML & DILC
\newcommand{\qILCDesign}{\boldsymbol{D}}
\newcommand{\qIMLDesign}{\boldsymbol{\hat{D}}}
\newcommand{\qLIML}{\hat{\qL}}
\newcommand{\qeR}{\qe_\mathrm{R}}

%% Gradients
%\newcommand{\grad}{\boldsymbol{\nabla}}

%% Functions
\newcommand{\qff}{\boldsymbol{f}}
\newcommand{\qpf}{\boldsymbol{p}}
\newcommand{\qmf}{\boldsymbol{m}}
\newcommand{\qXf}{\boldsymbol{A}}

% System variables
%% DILC
\newcommand{\qLift}{\mathcal{L}}
\newcommand{\qLu}{\boldsymbol{\mathcal{L}\idx{u}}}
\newcommand{\qLm}{\boldsymbol{\mathcal{L}\idx{m}}}
\newcommand{\qUb}{\bar{\qU}}
\newcommand{\qyh}{\hat{\qy}}
\newcommand{\qeh}{\hat{\qe}}
\newcommand{\qLh}{\hat{\qL}}
\newcommand{\qDeh}{\hat{\boldsymbol{\mathcal{D}}}}
\newcommand{\qDe}{{\boldsymbol{\mathcal{D}}}}
\newcommand{\qMt}{\tilde{\qM}}
\newcommand{\qPt}{\tilde{\qP}}
\newcommand{\qLt}{\tilde{\qL}}
\newcommand{\qQt}{\tilde{\qQ}}
\newcommand{\qSt}{\tilde{\qS}}
\newcommand{\qWt}{\tilde{\qW}}
\newcommand{\qRt}{\tilde{\qR}}
\newcommand{\qut}{\tilde{\qu}}
\newcommand{\qyt}{\tilde{\qy}}
\newcommand{\qet}{\tilde{\qe}}
\newcommand{\qzt}{\tilde{\qz}}
\newcommand{\qrt}{\tilde{\qr}}
\newcommand{\qXt}{\tilde{\qX}}

\newcommand{\qTb}{\bar{\qT}}
\newcommand{\qVb}{\bar{\qV}}

\newcommand{\qQh}{\hat{\qQ}}
\newcommand{\qSh}{\hat{\qS}}
\newcommand{\qXh}{\hat{\qX}}
\newcommand{\qWh}{\hat{\qW}}

% KL functions
\newcommand{\Lfunc}{\mathscr{L}}       % RSFS (from mathrsfs)
\newcommand{\Kfunc}{\mathscr{K}}
\newcommand{\KLfunc}{\Kfunc\negthinspace\negthinspace\Lfunc}

% Norms
\newcommand{\qTwoNorm}[1]{\left\| {#1} \right\|_{2}}
\newcommand{\qInfNorm}[1]{\left\| {#1} \right\|_\infty}
\newcommand{\qOneNorm}[1]{\left\| {#1} \right\|\idx{1}}
\newcommand{\qNorm}[1]{\left\| {#1} \right\|}
\newcommand{\qGivenNorm}{\qNorm{\boldsymbol{\cdot}}}

% Colors
\newcommand{\qred}[1]{{\color{red}#1}}
\newcommand{\imesorange}{E77B29}
\newcommand{\imesgruen}{C8D317}
\newcommand{\imesblauHundert}{00509B}
\newcommand{\imesblauZwanzig}{CCDCEB}
\newcommand{\imesblauVierzig}{99B9D8}

% own commands
% =====================================================
\newcommand{\eg}{e.\,g.,\,}
\newcommand{\ie}{i.\,e.,\,}

\newcommand*{\MNIW}{\mathcal{MNIW}}
\newcommand*{\IW}{\mathcal{IW}}

\newcommand{\del}{\partial}
\newcommand{\bi}[1]{\boldsymbol{#1}}
\newcommand{\ur}[1]{\mathrm{#1}}
\newcommand{\cali}[1]{\mathcal{#1}}

\newcommand{\ubar}[1]{\underaccent{\bar}{#1}}
\newcommand{\ToDo}[1]{\todo[size=\tiny]{#1}}

\newcommand{\spans}[1]{\spanop\left( #1 \right)}

\newcommand{\ToDos}[1]{\todo[size=\tiny]{#1}}

% house macros
\newcommand{\bth}{\boldsymbol{\theta}}
\newcommand{\bx}{\boldsymbol{x}}
\newcommand{\by}{\boldsymbol{y}}
\newcommand{\bu}{\boldsymbol{u}}
\newcommand{\bz}{\boldsymbol{z}}
\newcommand{\bh}{\boldsymbol{h}}
\newcommand{\be}{\boldsymbol{e}}
\newcommand{\bJ}{\boldsymbol{J}}
\newcommand{\br}{\boldsymbol{r}}
\newcommand{\bM}{\boldsymbol{M}}
\newcommand{\bs}{\boldsymbol{s}}
\newcommand{\bet}{\boldsymbol{\eta}}
\newcommand{\bmu}{\boldsymbol{\mu}}
\newcommand{\bSig}{\boldsymbol{\Sigma}}
\newcommand{\bLam}{\boldsymbol{\Lambda}}
\newcommand{\bep}{\boldsymbol{\epsilon}}
\newcommand{\bI}{\mathbf{I}}
\newcommand{\bzero}{\boldsymbol{0}}
\newcommand{\bv}{\boldsymbol{v}}
\newcommand{\bt}{\boldsymbol{t}}
\newcommand{\bmm}{\boldsymbol{m}}
\newcommand{\bq}{\boldsymbol{q}}
\newcommand{\bk}{\boldsymbol{k}}
\renewcommand{\N}{\mathcal{N}}  % \N is pre-defined by a loaded package; the house meaning wins
\newcommand{\Wset}{W}

% =====================================================

\maketitle

%\textbf{General info from l4dc organizers:}
%\begin{itemize}
%  \item Limit the main text (not counting acknowledgments or references) to 10 PMLR-formatted pages, using this template.
%  \item Include {\em in the main text} enough details, including proof details, to convince the reviewers of the contribution, novelty and significance of the submissions.
%  \item Make sure to cite references for related literature and for any claims that are not established in the paper using the \texttt{\textbackslash citep} and \texttt{\textbackslash citet} commands, e.g. \citep{Evangelisti.2024b}, \citet{Lutter.2019b}, \citet[Theorem 2.2.1]{Dai.2024}. We have provided a sample \texttt{.bib} file. 
%\end{itemize}

%%%%%%%%%%%%%%%%%%%%%%%%%%%%%%%%%%%%%%%%
%%%%%%%%%%%%%%%%%%%%%%%%%%%%%%%%%%%%%%%%
%%%            ABSTRACT              %%%
%%%%%%%%%%%%%%%%%%%%%%%%%%%%%%%%%%%%%%%%
%%%%%%%%%%%%%%%%%%%%%%%%%%%%%%%%%%%%%%%%

\begin{abstract}%
Port-Hamiltonian neural networks learn energy-consistent dynamics models from data, but provide no measure of their predictive uncertainty.
Related energy-constrained \ac{gp} models quantify this uncertainty in closed form, yet their cubic computational cost restricts them to sparse data.
To resolve this limitation, we propose \acp{bhnn}, which approximate a system's energy function, the Hamiltonian, with a neural Bayesian last layer, enabling closed-form uncertainty quantification of both the Hamiltonian and the state dynamics.
A closed-form expectation-maximization algorithm then learns the aleatoric measurement noise and the exact last-layer posterior, which captures epistemic uncertainty due to missing data, at negligible cost on top of standard network training.
We show that every posterior sample yields an energy-consistent port-Hamiltonian system, enabling multi-step uncertainty propagation, and that, for fixed features, the model is equivalent to an exact \ac{gp} port-Hamiltonian system with a learned finite-rank kernel.
On simulated benchmarks, \acp{bhnn} recover the noise level, distinguish in- from out-of-distribution states, and scale to datasets beyond the reach of \acp{gp}, requiring less training computation from $N\approx230$ on.
Thus, \acp{bhnn} provide uncertainty-aware, energy-consistent models for non-sparse data, e.g., for stochastic control or safety-critical applications.
\end{abstract}

\begin{keywords}%
\sloppy
  physics-informed learning, port-Hamiltonian system, uncertainty quantification, Bayesian last layer%
\end{keywords}

%%%%%%%%%%%%%%%%%%%%%%%%%%%%%%%%%%%%%%%%
%%%%%%%%%%%%%%%%%%%%%%%%%%%%%%%%%%%%%%%%
%%%         1 INTRODUCTION           %%%
%%%%%%%%%%%%%%%%%%%%%%%%%%%%%%%%%%%%%%%%
%%%%%%%%%%%%%%%%%%%%%%%%%%%%%%%%%%%%%%%%

\section{Introduction}\label{sec:intro}

\begin{figure}[htbp]
    \centering
    \footnotesize
    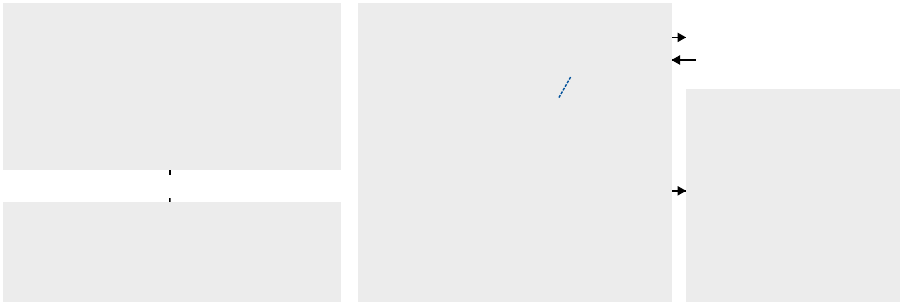
    \caption{Overview of the B-HNN. The Hamiltonian of a pHNN (Sec.~\ref{sec:phnn}) is modeled by a VBLL (Sec.~\textcolor{blue}{\ref{sec:bll}}), which yields a probabilistic Hamiltonian, and port-Hamiltonian dynamics with closed-form uncertainty (Sec.~\ref{sec:bphnn}). Deterministic components are shown in black, epistemic uncertainty in blue, and aleatoric uncertainty in green. The proposed B-HNNs enable learning uncertainty-aware, energy-consistent dynamics, while being scalable to non-sparse data regimes.}
    \label{fig:overview}
\end{figure}

Whenever learned dynamics models inform decisions, from stochastic \ac{mpc} \citep{mesbah2016stochasticmpc} to safety-critical applications, they must also describe uncertainty in their predictions.
Such models greatly benefit from physical prior knowledge, but when they are learned from data, their uncertainty has to be quantified as well.

For the physical prior, energy-structured approaches, such as \acp{lnn} or \acp{hnn}, have shown great success in providing data-efficient and well-generalizing models without requiring system-specific prior knowledge \citep{Greydanus.2019,Cranmer.2019}.
Extending them to dissipative systems with inputs, \acp{phnn} guarantee energy conservation or passivity by construction \citep{Roth.2025}, but provide only point predictions.
\Acp{gpphs} \citep{Beckers.2022} show that energy structure and uncertainty quantification can be combined in closed form, which makes them promising for uncertainty-aware control, but their exact training and inference scale cubically in the number of data points and the system dimension.
We review the related work in Section~\ref{sec:related_work}, and present an overview in Table~\ref{tab:lit_rev}. 

To overcome the limitations of existing work, we propose to approximate a system's Hamiltonian with a neural \ac{vbll} model.
We refer to this approach as \acf{bhnn} and show that it preserves the port-Hamiltonian structure for every posterior sample, provides closed-form uncertainty for both the dynamics and the learned Hamiltonian, decomposes uncertainty into epistemic and aleatoric parts, and scales linearly in the number of data points.
We further show that, for the learned features, \acp{bhnn} are equivalent to an exact \ac{gpphs} with a learned finite-rank kernel.
We evaluate \acp{bhnn} on three simulated systems, a nonlinear magnet oscillator, mass--spring chains of increasing dimension, and a damped and actuated double pendulum, against deterministic, unstructured, and \ac{gp}-based baselines.
Compared to a deterministic \ac{phnn}, the uncertainty quantification comes without loss in accuracy and at negligible computational cost; it recovers the measurement noise, rises with the model error out of distribution, and scales to datasets beyond the reach of exact \acp{gpphs}.

\begin{table}[htbp]
	\centering
	\caption{Approaches for learning system dynamics models.}
	{
		{\fontsize{9pt}{9pt}\selectfont
    \begin{tabular}{lclc}
    \toprule[1pt]
          & \textbf{\stack{Energy \\ consistent \\ (Fig.~\ref{fig:probabilistic_energy})}} & \textbf{\stack{Uncertainty \\ quantification \\ (Fig.~\ref{fig:uq_characteristics})}} & \textbf{\stack{Not limited to \\ sparse data \\ (Fig.~\ref{fig:performance_and_cost})}} \\
    \midrule
    Hamiltonian and Lagrangian \acsp{gp}, \eg \citep{Beckers.2022,Dai.2024,Evangelisti.2022b,Giacomuzzo.2024,Ross.2023,Tanaka.2022} & \cmark & \cmark (closed form) &       \\
    Hamiltonian and Lagrangian \acsp{nn}, \eg \citep{Greydanus.2019,Cranmer.2019,Hansen.2025,Liu.2024,Lutter.2019b,Roth.2025,Moradi.2026} & \cmark &  & \cmark \\
    Neural \acsp{ode}, \eg \citep{Chen.2018,Harting.2026} &       &  & \cmark \\
    (Variational) Bayesian last layer models, \eg \citep{Harrison.2024,brunzema2025bayesian, brunzema2026vision} &       & \cmark (closed form) & \cmark \\
    Bayesian \acsp{nn} \citep{Neal.1996,Jospin.2022} &       & \cmark (sampling) & ~(\cmark)\tablefootnote{Tractable with mini-batch inference, but not with full-batch \ac{mcmc}.} \\
    \midrule
    \textbf{Proposed} & \cmarkg & \cmarkg (closed form) & \cmarkg \\
    \bottomrule[1pt]
    \end{tabular}%
	}}
	\\[3pt]
	\label{tab:lit_rev}%
\end{table}%

%%%%%%%%%%%%%%%%%%%%%%%%%%%%%%%%%%%%%%%%
%%%%%%%%%%%%%%%%%%%%%%%%%%%%%%%%%%%%%%%%
%%%        2 RELATED WORK            %%%
%%%%%%%%%%%%%%%%%%%%%%%%%%%%%%%%%%%%%%%%
%%%%%%%%%%%%%%%%%%%%%%%%%%%%%%%%%%%%%%%%

\section{Related Work}\label{sec:related_work}
\paragraph{Energy-structured models.}
Instead of learning the system dynamics directly, energy-structured models learn a scalar function, such as the Lagrangian \citep{Lutter.2019b,Cranmer.2019} or the Hamiltonian \citep{Greydanus.2019}, and derive the dynamics from it.
Their physical structure therefore holds by construction rather than through a penalty term as in \acp{pinn} \citep{Raissi.2019}.
Extensions cover dissipative and controlled systems \citep{Hansen.2025,Liu.2024}, e.g., \acp{phnn} \citep{Roth.2025,Moradi.2026}, but are typically trained as point estimates.
Most approaches that add uncertainty quantification place a \ac{gp} prior on the Hamiltonian \citep{Beckers.2022,Ross.2023,Tanaka.2022,Ewering.2025} or the Lagrangian \citep{Dai.2024,Evangelisti.2022b,Giacomuzzo.2024,Ewering.2026b} and propagate it through the linear operator of the equations of motion.
This yields data-efficient models with closed-form posteriors that respect the physical structure, but their exact training scales cubically in the number of data points and the system dimension. Finite-rank approximations based on random Fourier features \citep{Tanaka.2022}, inducing points \citep{Ross.2023}, or Hilbert-space basis functions \citep{Ewering.2025} reduce this cost, but rely on a fixed basis that is not adapted to the data.

\paragraph{Uncertainty quantification for neural networks.}
Uncertainty quantification frameworks for \acp{nn} differ in where the uncertainty enters and therefore how it would interact with the physical structure. Mean-variance heads \citep{kendall2017uncertainties} attach it directly to the predicted dynamics and thus bypass the energy function, capturing only aleatoric uncertainty. 
Deep ensembles \citep{Lakshminarayanan.2017}, MC dropout \citep{gal2016dropout}, and \acp{bnn} \citep{Jospin.2022} place it on the parameters of the energy function, so that every sample remains an energy-structured model, but require multiple trainings or forward and backward passes and provide the predictive distribution only through samples, whose averaged predictions in general are no longer port-Hamiltonian.

\Acp{bll} restrict the Bayesian treatment to the output layer, which yields a closed-form Gaussian predictive distribution at the cost of a single forward pass \citep{Harrison.2024}, and have recently been applied as dynamics models in \ac{mpc} \citep{brunzema2026vision}.
This makes them a promising candidate for energy-structured models, whose energy function is linear in the last-layer weights and thus propagates the closed-form uncertainty exactly to the dynamics.

%%%%%%%%%%%%%%%%%%%%%%%%%%%%%%%%%%%%%%%%
%%%%%%%%%%%%%%%%%%%%%%%%%%%%%%%%%%%%%%%%
%%%            2 PROBLEM             %%%
%%%%%%%%%%%%%%%%%%%%%%%%%%%%%%%%%%%%%%%%
%%%%%%%%%%%%%%%%%%%%%%%%%%%%%%%%%%%%%%%%
 
\section{Problem Setting}\label{sec:problem}

We address the problem of learning energy-consistent, probabilistic state-space models that are not limited to sparse data.
As a physical prior, we use the port-Hamiltonian framework, which captures how energy is stored, dissipated, and exchanged in a unified way for mechanical, electrical, and electromechanical systems~\citep{vanderSchaft.2014}.
Formally, let $\boldsymbol{x}=(\boldsymbol{q},\boldsymbol{p})\in\mathbb{R}^{2d_s}$ collect the generalized positions and momenta of a system with $d_s$ degrees of freedom, and $\boldsymbol{u}\in\mathbb{R}^{d_u}$ its input. Its dynamics and port output are
\begin{equation}\label{eq:phs}
    \dot{\boldsymbol{x}} = \bigl(\boldsymbol{J}-\boldsymbol{R}\bigr)\nabla_{\boldsymbol{x}}H(\boldsymbol{x}) + \boldsymbol{G}\boldsymbol{u},
    \qquad
    \boldsymbol{y} = \boldsymbol{G}^\top\nabla_{\boldsymbol{x}}H(\boldsymbol{x}),
\end{equation}
with the Hamiltonian $H\colon\mathbb{R}^{2d_s}\to\mathbb{R}$, describing the energy stored in the system, and with interconnection matrix $\boldsymbol{J}=-\boldsymbol{J}^\top$, dissipation matrix $\boldsymbol{R}=\boldsymbol{R}^\top\succeq 0$, and input matrix $\boldsymbol{G}\in\mathbb{R}^{2d_s\times d_u}$.
We are given a dataset of $N$ samples $\mathcal{D}=\{(\boldsymbol{x}_n,\boldsymbol{u}_n,\boldsymbol{o}_n)\}_{n=1}^N$ with $\boldsymbol{o}_n=\dot{\boldsymbol{x}}_n+\boldsymbol{\varepsilon}_n$ and measurement noise $\boldsymbol{\varepsilon}_n$.

\begin{assumption}[Structure]\label{ass:structure}
The state is given in canonical coordinates, so that $\boldsymbol{J}=\left(\begin{smallmatrix}\boldsymbol{0}&\boldsymbol{I}_{d_s}\\-\boldsymbol{I}_{d_s}&\boldsymbol{0}\end{smallmatrix}\right)$, and $\boldsymbol{R}$, $\boldsymbol{G}$ are constant.
This is not restrictive for $\boldsymbol{J}$, since a map to canonical coordinates can be learned jointly~\citep{jin2022learning}.
\end{assumption}
\begin{assumption}[Noise]\label{ass:noise}
The measurement noise $\boldsymbol{\varepsilon}_n\overset{\text{i.i.d.}}{\sim}\mathcal{N}(\boldsymbol{0},\boldsymbol{\Sigma})$ with $\boldsymbol{\Sigma}=\operatorname{diag}(\sigma_1^2,\dots,\sigma_{2d_s}^2)$ is independent of $\boldsymbol{x}$ and $\boldsymbol{u}$.
States and inputs are noise-free, which is a reasonable approximation for many physical systems, whose states can be measured accurately, while their derivatives have to be estimated by numerical differentiation, which amplifies noise~\citep{Chartrand.2011}. 
\end{assumption}

Given $\mathcal{D}$, with $H$, $\boldsymbol{R}$, $\boldsymbol{G}$, and $\boldsymbol{\Sigma}$ unknown, we seek a probabilistic model of~\eqref{eq:phs}.
At a test input $(\boldsymbol{x}_*,\boldsymbol{u}_*)$, it should provide the predictive distributions $p(\boldsymbol{o}_*\mid\boldsymbol{x}_*,\boldsymbol{u}_*,\mathcal{D})$ and, up to an additive constant, $p(H(\boldsymbol{x}_*)\mid\mathcal{D})$. It should moreover decompose $\operatorname{Cov}[\boldsymbol{o}_*\mid\mathcal{D}] = \operatorname{Cov}[\dot{\boldsymbol{x}}_*\mid\mathcal{D}] + \boldsymbol{\Sigma}$ into epistemic uncertainty due to limited data and aleatoric measurement noise. %which benefits model interpretability. or: as required, e.g., by stochastic control.
The port-Hamiltonian structure, and with it the power balance, should hold for every realization of the model.
Finally, training and prediction should scale to large datasets and higher-dimensional systems.

%%%%%%%%%%%%%%%%%%%%%%%%%%%%%%%%%%%%%%%%
%%%%%%%%%%%%%%%%%%%%%%%%%%%%%%%%%%%%%%%%
%%%            3 B-pHNN              %%%
%%%%%%%%%%%%%%%%%%%%%%%%%%%%%%%%%%%%%%%%
%%%%%%%%%%%%%%%%%%%%%%%%%%%%%%%%%%%%%%%%

\section{Bayesian Port-Hamiltonian Neural Networks}\label{sec:bphnn}

Our construction places the uncertainty where it can be propagated through the physics exactly (Fig.~\ref{fig:overview}).
We treat all but the last layer of a deterministic \ac{phnn} as a feature extractor and show that the physical structure holds for any last-layer weights (Sec.~\ref{sec:phnn}).
The uncertainty is then modeled by a Bayesian last layer on these features (Sec.~\ref{sec:bll}), and Sec.~\ref{sec:training} derives a tailored training procedure.

\subsection{Port-Hamiltonian Neural Networks}\label{sec:phnn}

As typical for (port-)Hamiltonian neural networks~\citep{Greydanus.2019,Roth.2025}, we parameterize the Hamiltonian by a neural network.
Motivated by Bayesian last-layer approaches~\citep{Harrison.2024}, however, we distinguish the last-layer weights $\boldsymbol{w}\in\mathbb{R}^{d_\varPhi}$ from the preceding feature extractor $\boldsymbol{\varPhi}$ with parameters $\boldsymbol{\theta}_\varPhi$,
\begin{equation}\label{eq:H_param}
    H(\boldsymbol{x}) = \boldsymbol{w}^\top\boldsymbol{\varPhi}(\boldsymbol{x};\boldsymbol{\theta}_\varPhi).
\end{equation}
For a point estimate $\boldsymbol{w}$ that is learned jointly with $\boldsymbol{\theta}_\varPhi$, this is the usual output layer of an \ac{hnn} or \ac{phnn}.
We omit a bias, since $H$ enters~\eqref{eq:phs} only through its gradient.
This gradient is $\nabla_{\boldsymbol{x}}H = \boldsymbol{\varPsi}(\boldsymbol{x})\boldsymbol{w}$, where $\boldsymbol{\varPsi} = [\nabla_{\boldsymbol{x}}\varPhi_1,\dots,\nabla_{\boldsymbol{x}}\varPhi_{d_\varPhi}]\in\mathbb{R}^{2d_s\times d_\varPhi}$ collects the gradients of the individual features and is readily available by automatic differentiation.
Inserting it into~\eqref{eq:phs} shows that the dynamics are affine in $\boldsymbol{w}$,
\begin{equation}\label{eq:phnn}
    \dot{\boldsymbol{x}} = \boldsymbol{A}(\boldsymbol{x})\,\boldsymbol{w} + \boldsymbol{G}\boldsymbol{u},
    \qquad
    \boldsymbol{A}(\boldsymbol{x}) = \boldsymbol{J}_R\,\boldsymbol{\varPsi}(\boldsymbol{x})\in\mathbb{R}^{2d_s\times d_\varPhi},
    \qquad
    \boldsymbol{J}_R = \boldsymbol{J}-\boldsymbol{R},
\end{equation}
where $\boldsymbol{A}$ maps the weights to the state derivative and carries the port-Hamiltonian structure through $\boldsymbol{J}_R$.
With $\boldsymbol{J}$ fixed by Assumption~\ref{ass:structure}, the constant matrices $\boldsymbol{R}=\boldsymbol{L}\boldsymbol{L}^\top$, with lower-triangular $\boldsymbol{L}$, and $\boldsymbol{G}$ are learned as point estimates with parameters $\boldsymbol{\theta}_R$ and $\boldsymbol{\theta}_G$, and we collect all deterministic parameters in $\boldsymbol{\theta}=(\boldsymbol{\theta}_\varPhi,\boldsymbol{\theta}_R,\boldsymbol{\theta}_G)$.
As in any \ac{hnn}, training differentiates $\boldsymbol{\varPsi}$ once more, so the activation functions must be twice continuously differentiable.

The parameterization preserves the physical structure for any value of the last-layer weights, which is the basis for adding uncertainty to them.
\begin{proposition}[Power balance for every weight realization]\label{prop:structure}
For every weight realization $\tilde{\boldsymbol{w}}\in\mathbb{R}^{d_\varPhi}$, the model $\dot{\boldsymbol{x}} = \boldsymbol{J}_R\nabla_{\boldsymbol{x}}\tilde{H}(\boldsymbol{x}) + \boldsymbol{G}\boldsymbol{u}$ with $\tilde{H} = \tilde{\boldsymbol{w}}^\top\boldsymbol{\varPhi}$, port output $\boldsymbol{y} = \boldsymbol{G}^\top\nabla_{\boldsymbol{x}}\tilde{H}(\boldsymbol{x})$, and $\boldsymbol{J}_R$, $\boldsymbol{G}$ as above is a port-Hamiltonian system and satisfies the power balance
\begin{equation}\label{eq:power_balance}
    \frac{\mathrm{d}}{\mathrm{d}t}\tilde{H}(\boldsymbol{x}(t))
    = \boldsymbol{y}^\top\boldsymbol{u} - \underbrace{\nabla_{\boldsymbol{x}}\tilde{H}^\top\boldsymbol{R}\,\nabla_{\boldsymbol{x}}\tilde{H}}_{\text{dissipated power}\,\ge\,0}
    \;\le\; \boldsymbol{y}^\top\boldsymbol{u},
\end{equation}
i.e., the energy changes only by the supplied power $\boldsymbol{y}^\top\boldsymbol{u}$ minus dissipation.
In particular, $\tilde{H}$ is conserved for $\boldsymbol{R}=\boldsymbol{0}$ and $\boldsymbol{u}=\boldsymbol{0}$, and, for trajectories that remain in a compact set $\mathcal{X}\subset\mathbb{R}^{2d_s}$, e.g., an operating region, the model is passive with storage function $\tilde{H}-\min_{\mathcal{X}}\tilde{H}$.
\begin{proof}
    see Appendix~\ref{app:power_balance_proof}.
\end{proof}
\end{proposition}

\subsection{Bayesian Last Layer and Predictive Distribution}\label{sec:bll}

While the aleatoric uncertainty of Sec.~\ref{sec:problem} is captured by the noise covariance $\boldsymbol{\Sigma}$, we capture the epistemic uncertainty, as in Bayesian last-layer models~\citep{Harrison.2024}, by Gaussian last-layer weights with the prior $p(\boldsymbol{w}) = \mathcal{N}(\boldsymbol{w};\,\boldsymbol{0},\,\sigma_w^2\boldsymbol{I}_{d_\varPhi})$, while $\boldsymbol{\theta}$ remains a point estimate.
With $\boldsymbol{A}_n=\boldsymbol{A}(\boldsymbol{x}_n)$, the model~\eqref{eq:phnn}, the observation model $\boldsymbol{o}_n=\dot{\boldsymbol{x}}_n+\boldsymbol{\varepsilon}_n$, and Assumption~\ref{ass:noise} give the likelihood
\begin{equation}\label{eq:likelihood}
    p(\boldsymbol{o}_n\mid\boldsymbol{x}_n,\boldsymbol{u}_n,\boldsymbol{w})
    = \mathcal{N}\bigl(\boldsymbol{o}_n;\,\boldsymbol{A}_n\boldsymbol{w} + \boldsymbol{G}\boldsymbol{u}_n,\,\boldsymbol{\Sigma}\bigr).
\end{equation}
This model differs from the standard \ac{vbll} in two aspects. First, $\boldsymbol{\Sigma}$ is diagonal, i.e., the noise is independent across output components.
Second, the noise acts on the model output $\dot{\boldsymbol{x}}$ instead of the last-layer output $H$, which is never observed.
Hence, all $2d_s$ output components share the weight vector $\boldsymbol{w}$ and differ only in their rows of $\boldsymbol{A}_n$, which carry the physical structure into the uncertainty.
For given $\boldsymbol{\theta}$, the input term is known, so with the pseudo-measurements $\boldsymbol{z}_n = \boldsymbol{o}_n - \boldsymbol{G}\boldsymbol{u}_n \sim \mathcal{N}(\boldsymbol{A}_n\boldsymbol{w},\boldsymbol{\Sigma})$, the likelihood~\eqref{eq:likelihood} and the prior define a Bayesian linear regression with design matrices $\boldsymbol{A}_n$, for which the prior is conjugate.
Bayes' rule therefore yields the Gaussian posterior \citep[Sec.~3.3]{bishop2006pattern}, see Appendix~\ref{app:posterior},
\begin{equation}\label{eq:posterior}
    p(\boldsymbol{w}\mid\mathcal{D},\boldsymbol{\Sigma}) = \mathcal{N}(\boldsymbol{w};\,\bar{\boldsymbol{w}},\boldsymbol{S}),
    \qquad
    \boldsymbol{S}^{-1} = \sigma_w^{-2}\boldsymbol{I}_{d_\varPhi} + \sum_{n=1}^N\boldsymbol{A}_n^\top\boldsymbol{\Sigma}^{-1}\boldsymbol{A}_n,
    \qquad
    \bar{\boldsymbol{w}} = \boldsymbol{S}\sum_{n=1}^N\boldsymbol{A}_n^\top\boldsymbol{\Sigma}^{-1}\boldsymbol{z}_n,
\end{equation}
whose covariance $\boldsymbol{S}$ describes the model's epistemic uncertainty. The posterior depends on $\boldsymbol{\Sigma}$ and, through $\boldsymbol{A}_n$ and $\boldsymbol{z}_n$, on $\boldsymbol{\theta}$, both of which are learned in Sec.~\ref{sec:training}, which also shows that~\eqref{eq:posterior} is the maximizer of the variational Bayesian last-layer objective.

For control, we need predictions of the dynamics.
At a test input $(\boldsymbol{x}_*,\boldsymbol{u}_*)$ with $\boldsymbol{A}_*=\boldsymbol{A}(\boldsymbol{x}_*)$, the measurement $\boldsymbol{o}_*$ is affine in the independent Gaussians $\boldsymbol{w}$ and $\boldsymbol{\varepsilon}$, so
\begin{equation}\label{eq:pred}
    p(\boldsymbol{o}_*\mid\boldsymbol{x}_*,\boldsymbol{u}_*,\mathcal{D}) = \mathcal{N}\Bigl(
    \boldsymbol{A}_*\bar{\boldsymbol{w}} + \boldsymbol{G}\boldsymbol{u}_*,\;
    \underbrace{\boldsymbol{A}_*\boldsymbol{S}\boldsymbol{A}_*^\top}_{\text{epistemic}}
    + \underbrace{\boldsymbol{\Sigma}}_{\text{aleatoric}}\Bigr),
\end{equation}
which realizes the decomposition of Sec.~\ref{sec:problem}.
Likewise, the learned energy is Gaussian with mean $\bar{\boldsymbol{w}}^\top\boldsymbol{\varPhi}(\boldsymbol{x}_*)$ and purely epistemic variance $\boldsymbol{\varPhi}(\boldsymbol{x}_*)^\top\boldsymbol{S}\,\boldsymbol{\varPhi}(\boldsymbol{x}_*)$, and, as it is only defined up to a constant, we report it relative to a reference state.
Multi-step predictions follow by integrating the dynamics for posterior samples of $\boldsymbol{w}$, each of which is, like the mean, port-Hamiltonian by Prop.~\ref{prop:structure}.

%%%%%%%%%%%%%%%%%%%%%%%%%%%%%%%%%%%%%%%%
%%%%%%%%%%%%%%%%%%%%%%%%%%%%%%%%%%%%%%%%
%%%           4 TRAINING             %%%
%%%%%%%%%%%%%%%%%%%%%%%%%%%%%%%%%%%%%%%%
%%%%%%%%%%%%%%%%%%%%%%%%%%%%%%%%%%%%%%%%

\section{Training}\label{sec:training}

Training learns the deterministic parameters $\boldsymbol{\theta}$ and the noise covariance $\boldsymbol{\Sigma}$, which determine the posterior~\eqref{eq:posterior}.
In principle, both follow from maximizing the evidence, whose lower bound, the \ac{elbo}, also recovers the exact posterior (Sec.~\ref{sec:elbo}).
Rather than maximizing it jointly, we learn $\boldsymbol{\theta}$ by standard \ac{phnn} training and then fit $\boldsymbol{\Sigma}$ and the exact posterior for the frozen features at negligible cost by a closed-form \ac{em} algorithm (Sec.~\ref{sec:em}).

\subsection{Training Objective}\label{sec:elbo}

We seek the parameters that best explain the data with the weights marginalized out, i.e., that maximize the evidence $p(\mathcal{D}\mid\boldsymbol{\theta},\boldsymbol{\Sigma})$.
For fixed $\boldsymbol{\theta}$, this evidence is available in closed form, but it has no closed-form maximizer in $\boldsymbol{\Sigma}$, since it implicitly contains the posterior, which itself depends on $\boldsymbol{\Sigma}$.
As in \acp{vbll}~\citep{Harrison.2024}, we therefore introduce a Gaussian variational posterior $q(\boldsymbol{w})=\mathcal{N}(\boldsymbol{w};\bar{\boldsymbol{w}},\boldsymbol{S})$ with free mean $\bar{\boldsymbol{w}}$ and covariance $\boldsymbol{S}$, reusing the symbols of~\eqref{eq:posterior} since the optimal $q$ coincides with the posterior (Sec.~\ref{sec:em}).
Rearranging Bayes' rule shows that the \ac{elbo} can be written in two equivalent forms (Appendix~\ref{app:elbo}),
\begin{subequations}\label{eq:elbo}
\begin{align}
    \mathrm{ELBO}(\boldsymbol{\theta},q,\boldsymbol{\Sigma})
    &= \log p(\mathcal{D}\mid\boldsymbol{\theta},\boldsymbol{\Sigma}) - D_\mathrm{KL}\bigl(q(\boldsymbol{w})\,\|\,p(\boldsymbol{w}\mid\mathcal{D},\boldsymbol{\Sigma})\bigr) \label{eq:elbo:I}\\
    &= \sum_{n=1}^N\Bigl(
    \underbrace{\log\mathcal{N}\bigl(\boldsymbol{z}_n;\boldsymbol{A}_n\bar{\boldsymbol{w}},\,\boldsymbol{\Sigma}\bigr)}_{\text{data fit of the mean}}
    - \underbrace{\tfrac12\operatorname{tr}\bigl(\boldsymbol{\Sigma}^{-1}\boldsymbol{A}_n\boldsymbol{S}\boldsymbol{A}_n^\top\bigr)}_{\text{epistemic spread}}\Bigr)
    - \underbrace{D_\mathrm{KL}\bigl(q(\boldsymbol{w})\|p(\boldsymbol{w})\bigr)}_{\text{regularization}} \label{eq:elbo:II}
\end{align}
\end{subequations}
Each form isolates one group of variables and thus suits the optimization of one of them.
In form~\eqref{eq:elbo:I}, $q$ enters only through the \ac{kl} divergence to the posterior.
As this divergence is non-negative, the \ac{elbo} lower-bounds the log evidence, and because the posterior~\eqref{eq:posterior} is Gaussian, the bound is tight for $q=p(\boldsymbol{w}\mid\mathcal{D},\boldsymbol{\Sigma})$.
This makes form~\eqref{eq:elbo:I} the basis for optimizing $q$.
In form~\eqref{eq:elbo:II}, the posterior no longer appears, so for given $q$, the noise $\boldsymbol{\Sigma}$ enters only explicitly through the data-fit and spread terms, which makes form~\eqref{eq:elbo:II} the basis for optimizing $\boldsymbol{\Sigma}$.

To regularize the noise estimate and exclude the degenerate solution $\boldsymbol{\Sigma}\to\boldsymbol{0}$, we follow \citet{Harrison.2024} and place an inverse-Wishart prior $p(\boldsymbol{\Sigma})=\mathcal{W}^{-1}(\boldsymbol{\Sigma};\,v\boldsymbol{I},\nu_0)$ with hyperparameters $v,\nu_0$ on the noise covariance, yielding the final training objective $\mathcal{L} = \mathrm{ELBO} + \log p(\boldsymbol{\Sigma})$.

\subsection{Two-Phase Training with Closed-Form EM}\label{sec:em}

\citet{Harrison.2024} train \acp{vbll} either jointly or by post-training, i.e., by first training a deterministic network and then fitting the Bayesian last layer on its frozen features.
For the \ac{bhnn}, we adopt post-training: phase~1 learns the features $\boldsymbol{\theta}$, and phase~2 fits the uncertainty, i.e., $q$ and $\boldsymbol{\Sigma}$, for frozen $\boldsymbol{\theta}$. There are three reasons for this: 
First, this enables us to use the closed-form maximizers over $q$ and $\boldsymbol{\Sigma}$ derived in this section so that we obtain the exact rather than a merely variational posterior. Second, this makes phase~1 standard deterministic \ac{phnn} training, so uncertainty can be added to any trained \ac{phnn} at negligible cost. Finally, in our experiments, joint training yielded more overconfident uncertainty (Appendix~\ref{app:joint_training}).

\paragraph{Phase 1: deterministic features.}
Phase~1 trains a deterministic \ac{phnn}, i.e., it learns $\boldsymbol{\theta}$ jointly with a point estimate of $\boldsymbol{w}$ by minimizing $\frac1N\sum_n\|\boldsymbol{z}_n-\boldsymbol{A}_n\boldsymbol{w}\|_2^2$, where both $\boldsymbol{z}_n$ and $\boldsymbol{A}_n$ depend on $\boldsymbol{\theta}$.
This maximizes the data-fit term of~\eqref{eq:elbo:II} for a point estimate of $\boldsymbol{w}$ and $\boldsymbol{\Sigma}=\boldsymbol{I}$.

\paragraph{Phase 2: uncertainty quantification.}
For frozen $\boldsymbol{\theta}$, the pseudo-measurements $\boldsymbol{z}_n$ and design matrices $\boldsymbol{A}_n$ are fixed, so the model reduces to the \ac{blr} of Sec.~\ref{sec:bll}, with phase~2 fitting both its posterior $q$ and its noise covariance $\boldsymbol{\Sigma}$.
Since all $2d_s$ output components derive from the same Hamiltonian, they share one weight vector $\boldsymbol{w}$ and differ only in their rows $\boldsymbol{a}_{n,i}^\top$ of $\boldsymbol{A}_n$, so the \ac{blr} does not decouple into the per-output regressions of existing \ac{em} algorithms for multi-output \acp{bll}~\citep{wang2024multivariate}.
Maximizing $\mathcal{L}$ over $q$ and $\boldsymbol{\Sigma}$ jointly is not possible in closed form: the posterior over the weights requires the noise, and estimating the noise requires the posterior.
\ac{em}~\citep{Dempster.1977} resolves this by alternating two closed-form steps, each based on one form of~\eqref{eq:elbo}.

\emph{E-step:}
For fixed $\boldsymbol{\Sigma}$, form~\eqref{eq:elbo:I} is maximized by the posterior~\eqref{eq:posterior} for the current noise (Appendix~\ref{app:em}). \citet{brunzema2025bayesian} also showed this for standard \acp{vbll} using recursive update formulas per data point.

\emph{M-step:}
For fixed $q$, $\bar{\boldsymbol{w}}$ and $\boldsymbol{S}$ in form~\eqref{eq:elbo:II} are constants, and for diagonal $\boldsymbol{\Sigma}$, $\mathcal{L}$ decouples into one scalar problem per noise variance, maximized by (Appendix~\ref{app:em})
\begin{equation}\label{eq:mstep}
    \sigma_i^2 = \frac{N\rho_i + v}{N+\kappa},
    \qquad
    \rho_i = \frac1N\sum_{n=1}^N\Bigl[\underbrace{\bigl(z_{n,i}-\boldsymbol{a}_{n,i}^\top\bar{\boldsymbol{w}}\bigr)^2}_{\text{residual of the mean}} + \underbrace{\boldsymbol{a}_{n,i}^\top\boldsymbol{S}\,\boldsymbol{a}_{n,i}}_{\text{epistemic spread}}\Bigr],
\end{equation}
with $\kappa=\nu_0+2d_s+1$.
Since the E-step makes the bound~\eqref{eq:elbo:I} tight and the M-step can only increase it, $\mathcal{L}$ never decreases over the iterations (Appendix~\ref{app:em}, Alg.~\ref{alg:training}).

\subsection{Relation to Gaussian Process Port-Hamiltonian Systems}\label{sec:gp_relation}

\acp{gpphs}~\citep{Beckers.2022} are the established closed-form, structure-preserving alternative to the proposed \acp{bhnn}.
They place a \ac{gp} prior $H\sim\mathcal{GP}(0,k_H)$ on the Hamiltonian and obtain the matrix-valued kernel
$\boldsymbol{k}_{\mathrm{phs}}(\boldsymbol{x},\boldsymbol{x}') = \boldsymbol{J}_R\nabla_{\boldsymbol{x}}\nabla_{\boldsymbol{x}'}^\top k_H(\boldsymbol{x},\boldsymbol{x}')\boldsymbol{J}_R^\top$
for $\boldsymbol{f} = \boldsymbol{J}_R\nabla_{\boldsymbol{x}}H$.
For fixed $\boldsymbol{\theta}$, the \ac{bhnn} is the weight-space view
of such a \ac{gpphs} with a finite-rank Hamiltonian kernel.

\begin{proposition}[\ac{bhnn} as a \ac{gpphs}]\label{prop:gp_equivalence}
For fixed $\boldsymbol{\theta}$ and $\boldsymbol{\Sigma}$, the B-HNN is a GP-PHS with the Hamiltonian kernel
$k_\varPhi(\boldsymbol{x},\boldsymbol{x}') = \sigma_w^2\boldsymbol{\varPhi}(\boldsymbol{x};\boldsymbol{\theta}_\varPhi)^\top\boldsymbol{\varPhi}(\boldsymbol{x}';\boldsymbol{\theta}_\varPhi)$:
both define the same joint distribution of $H$, $\boldsymbol{f}$, and the data.
In particular, the predictive distributions of the dynamics~\eqref{eq:pred} and of the Hamiltonian (Sec.~\ref{sec:bll}), computed from the posterior~\eqref{eq:posterior}, and the evidence are those of this GP-PHS.
\begin{proof}
    see Appendix~\ref{app:gp_equivalence_proof}.
\end{proof}
\end{proposition}

This has three consequences.
First, phase~2 computes the exact \ac{gpphs} posterior in $\mathcal{O}(d_sd_\varPhi^2+d_\varPhi^3)$ per \ac{em} iteration, after a single $\mathcal{O}(Nd_sd_\varPhi^2)$ pass, instead of $\mathcal{O}((d_sN)^3)$, and learns $\boldsymbol{\Sigma}$ by type-II \ac{map} like the \ac{gpphs} hyperparameters.
Second, the models differ mainly in the Hamiltonian kernel: the \ac{gpphs} fits hyperparameters of a fixed kernel family, typically the squared exponential, whereas the \ac{bhnn} learns a finite-rank kernel $k_\varPhi$ in phase~1; Proposition~\ref{prop:structure} is thus the counterpart of \citet[Prop.~1]{Beckers.2022}.
Third, ``exact'' means exact given the features, which are fitted to the same data without uncertainty, so the posterior can be overconfident \citep{calvo-ordonez2026bayesian}.
Moreover, $k_\varPhi$ has rank at most $d_\varPhi$, so the model cannot express uncertainty about Hamiltonians outside the span of its features, unlike the infinite-rank squared exponential kernel of the \ac{gpphs}.

%%%%%%%%%%%%%%%%%%%%%%%%%%%%%%%%%%%%%%%%
%%%%%%%%%%%%%%%%%%%%%%%%%%%%%%%%%%%%%%%%
%%%          5 EXPERIMENTS           %%%
%%%%%%%%%%%%%%%%%%%%%%%%%%%%%%%%%%%%%%%%
%%%%%%%%%%%%%%%%%%%%%%%%%%%%%%%%%%%%%%%%

\section{Empirical Results}\label{sec:empirical_results}

\paragraph{Study Design}
We structure the experiments along the three properties identified in Table~\ref{tab:lit_rev} on three test systems: \emph{(i)} the nonlinear magnet oscillator of \citet{Li.2024b}, whose double-well potential has two stable equilibria separated by an energy barrier, \emph{(ii)} linear mass--spring chains of up to 5 masses, both conservative and unactuated ($\boldsymbol{R}=\boldsymbol{G}=\boldsymbol{0}$), and \emph{(iii)} a damped and actuated double pendulum, on which the \ac{bhnn} also recovers $\boldsymbol{R}$ and $\boldsymbol{G}$ (Appendix~\ref{app:additional_tasks}).
We compare against \emph{(a)} deterministic \acp{hnn}, \emph{(b)} \acp{node}, \emph{(c)} a \ac{node} with a \ac{vbll} output layer, denoted VBLL, and \emph{(d)} the exact \ac{gpphs}~\citep{Beckers.2022}, run with PyGpPhs~\citep{Li.2024b}. 
We report medians with min--max bands over 10 seeds unless stated otherwise, each drawing new training data, measurement noise, and network initialization.
Appendix~\ref{app:experiment_details} gives the system parameters, data generation, baseline settings, metric definitions, and the protocol of every figure.

\paragraph{Energy Consistency under Uncertainty}\label{sec:exp_energy}

\begin{figure}[t]
    \centering
    \includegraphics{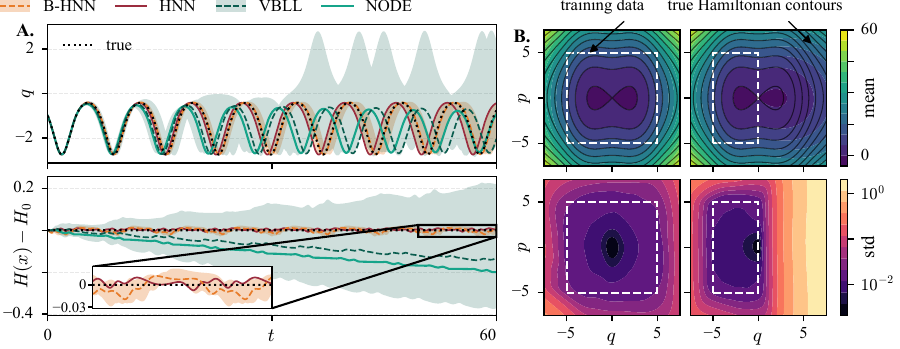}
    \caption[Predicted trajectories and learned Hamiltonians]{\textbf{B-HNNs quantify uncertainty without losing energy consistency}, shown for one instance of the magnet oscillator. (A) Rollouts of position $q$ (top) and drift $H(\boldsymbol{x})-H_0$ of the true Hamiltonian along each predicted trajectory (bottom). Bayesian models show the posterior-mean rollout and a min--max band over 20 rollouts with one posterior weight sample each. (B) Posterior mean (top) and standard deviation (bottom) of the learned Hamiltonian relative to $\boldsymbol{x}_{\mathrm{ref}}=\boldsymbol{0}$, for the full (left) and the halved (right) training domain.
    }
    \label{fig:probabilistic_energy}
\end{figure}

We first evaluate energy consistency under uncertainty on the magnet oscillator (Fig.~\ref{fig:probabilistic_energy}A) and examine the probabilistic model of the energy itself (Fig.~\ref{fig:probabilistic_energy}B).

Since every posterior sample of the \ac{bhnn} is a Hamiltonian system (Prop.~\ref{prop:structure}), each sampled rollout conserves its learned energy, and the true energy only oscillates boundedly around $H_0$ instead of drifting (Fig.~\ref{fig:probabilistic_energy}A, bottom); as for the \ac{hnn}, the predicted states thus remain on the true orbit (top).
In contrast, the energy of the unstructured \ac{node} and \ac{vbll} drifts, and the \ac{vbll} samples spread over energies far from $H_0$, some even crossing the barrier at $q=0$ into the other well.
Beyond the dynamics, the \ac{bhnn} quantifies its uncertainty about the energy itself, which the \ac{hnn} provides only as a point estimate and the \ac{node} and \ac{vbll} not at all (Fig.~\ref{fig:probabilistic_energy}B).
Inside the training domain, the mean matches the true contours and the standard deviation is small.
Outside, the mean increasingly departs from the true contours and the standard deviation grows steeply, most clearly in the unobserved half when the training domain is halved.

Thus, \acp{bhnn} provide uncertainty that respects the energy structure, while uncertainty added to an unstructured model, as in the \ac{vbll}, spreads over physically inconsistent trajectories.

\paragraph{Uncertainty Quantification Characteristics}\label{sec:exp_uq}

\begin{figure}[t]
    \centering
    \includegraphics{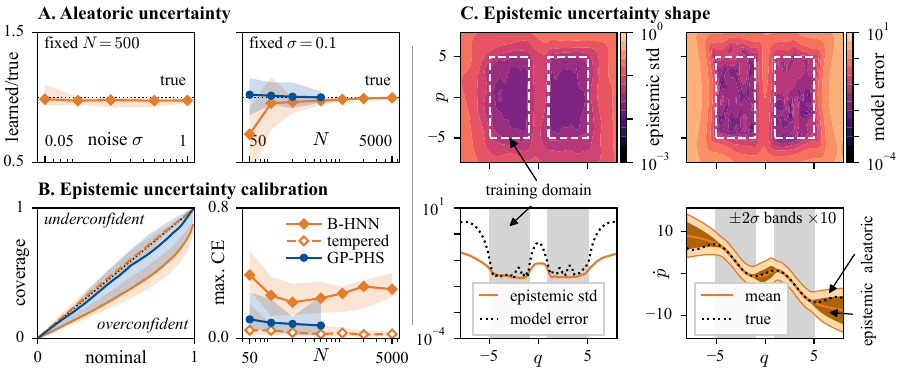}
    \caption[Aleatoric and epistemic uncertainty of the \ac{bhnn}]{\textbf{Uncertainty Quantification}, decomposed into aleatoric and epistemic parts, is provided by \acp{bhnn} and shown here on the magnet oscillator. (A) Ratio of the learned to the realized noise standard deviation over the noise level at $N=500$ (left) and over $N$ at $\sigma=0.1$ (right). (B) Epistemic calibration curve at $N=500$ (left) and maximum calibration error over $N$ (right). (C) Training data with a gap $q\in(-1,1)$, one instance: epistemic standard deviation and true model error over the state space (top) and along $q$ as medians over $|p|\le5$ (bottom left), and the prediction of $\dot{p}$ at $p=0$ with two-standard-deviation bands of the epistemic and aleatoric uncertainty, widened tenfold (bottom right).}
    \label{fig:uq_characteristics}
\end{figure}

Second, on the magnet oscillator we test whether $\boldsymbol{\Sigma}$ recovers the noise level (Fig.~\ref{fig:uq_characteristics}A), whether the epistemic uncertainty is calibrated (Fig.~\ref{fig:uq_characteristics}B), and how both behave in and out of distribution (Fig.~\ref{fig:uq_characteristics}C).

The learned noise standard deviations $\sigma_i$ match the realized standard deviation of the drawn noise across noise levels (Fig.~\ref{fig:uq_characteristics}A, left) and for $N\ge100$ (right). 
For $N=50$, with more last-layer weights than measurements, the model partly fits and thus underestimates the noise.

In terms of epistemic uncertainty, evaluated against noise-free derivatives alone (Appendix~\ref{app:experiment_metrics}), the \ac{bhnn} is overconfident: its intervals contain the true derivative less often than nominal (Fig.~\ref{fig:uq_characteristics}B, left), with a max.~CE of $0.2$ to $0.4$ (right), whereas the \ac{gpphs} is close to calibrated. 
The posterior covariance $\boldsymbol{S}$ is exact only given the features (Sec.~\ref{sec:gp_relation}), which are point estimates fitted to the same data, so $\boldsymbol{S}$ misses their uncertainty and is thus overconfident, as expected from a \ac{bll} method~\citep{calvo-ordonez2026bayesian}.
A tempered likelihood, chosen on noise-free validation derivatives as a diagnostic (Appendix~\ref{app:experiment_metrics}), nearly calibrates the \ac{bhnn}, so in distribution the overconfidence is mainly one of scale, not shape.

With a gap $q\in(-1,1)$ in the training data, the epistemic standard deviation rises in the gap and outside the training domain together with the true model error (Fig.~\ref{fig:uq_characteristics}C), separating in- from out-of-distribution states.
Accordingly, the aleatoric part dominates the one-step prediction of $\dot p$ inside the training domain and the epistemic part outside it (bottom right).

Thus, the aleatoric uncertainty of the \ac{bhnn} matches the measurement noise, and its epistemic uncertainty tracks the model error, albeit at a lower level.

\paragraph{Scalability with Dataset Size and Dimension}\label{sec:exp_scaling}

\begin{figure}[t]
  \centering
  \begin{tikzpicture}
    \node[anchor=south west, inner sep=0] (img) {\includegraphics{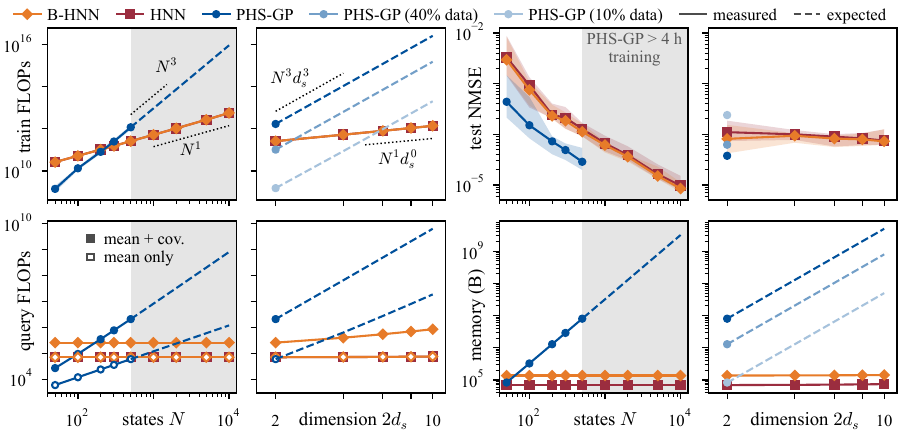}};
    \begin{scope}[x={(img.south east)}, y={(img.north west)}]
      \node[anchor=west, font=\scriptsize, inner sep=0] at (0.30,0.89)
        {\textbf{(see Remark~\ref{rem:gp_projection})}};
    \end{scope}
  \end{tikzpicture}
  \caption[Cost and accuracy over dataset size and system dimension]{\textbf{Scalability of the B-HNN, whose cost grows at most linearly in $N$ and $d_s$}, whereas that of the GP-PHS grows cubically in $d_sN$; compared to the HNN, the uncertainty quantification adds almost no cost. Training FLOPs and test NMSE (top), prediction FLOPs per query and model size (bottom) over the dataset size $N$ (magnet oscillator) and the system dimension $2d_s$ (mass--spring chains, $N=500\,d_s$). Solid lines are measured, dashed lines projected for the GP-PHS, over the dimension also for $40\,\%$ and $10\,\%$ of the data; the gray region marks $N$ beyond the largest fitted GP-PHS.}
  \label{fig:performance_and_cost}
\end{figure}

Third, we compare the training and prediction cost of the \ac{bhnn} and the \ac{gpphs} in FLOPs over the dataset size and the system dimension (Fig.~\ref{fig:performance_and_cost}), projecting the \ac{gpphs} where it cannot be fitted (Remark~\ref{rem:gp_projection}).

The training cost of the \ac{bhnn} grows linearly in $N$, that of the \ac{gpphs} cubically, so the \ac{gpphs} is cheaper only below $N\approx230$.
Although the \ac{gpphs} is more data-efficient, the \ac{bhnn} keeps improving for larger $N$, whereas the projected cost of the \ac{gpphs} exceeds its cost by more than three orders of magnitude at $N=10^4$.
The uncertainty quantification is almost free: phase~2 adds at most $0.5\,\%$ to the training FLOPs at $N\geq100$, so the \ac{bhnn} matches the \ac{hnn} in both training cost and \ac{nmse} over $N$ and $d_s$.
Over the dimension, the training cost of the \ac{bhnn} grows only linearly, due to $N=500\,d_s$, and is almost independent of $d_s$ per data point.
For the \ac{gpphs}, the kernel matrix of size $2d_sN=1000\,d_s^2$ grows quadratically in $d_s$, so its projected cost grows with $d_s^6$ and its ratio to that of the \ac{bhnn} with $d_s^5$, from $6.6$ at $2d_s=2$ to $1.9\cdot10^4$ at $2d_s=10$.
Even with only $40\,\%$ or $10\,\%$ of the data, which bracket the accuracy of the \ac{bhnn} at $2d_s=2$, the \ac{gpphs} would be more expensive from $2d_s=4$ and $6$ on, respectively.
For control, the prediction cost matters as well: the \ac{bhnn} predicts mean and covariance at a cost and model size independent of $N$, whereas the cost per query of the \ac{gpphs} grows linearly in $N$ for the mean and quadratically for the covariance, as does its model size (bottom row).

%%%%%%%%%%%%%%%%%%%%%%%%%%%%%%%%%%%%%%%%
%%%%%%%%%%%%%%%%%%%%%%%%%%%%%%%%%%%%%%%%
%%%          7 DISCUSSION            %%%
%%%%%%%%%%%%%%%%%%%%%%%%%%%%%%%%%%%%%%%%
%%%%%%%%%%%%%%%%%%%%%%%%%%%%%%%%%%%%%%%%

\section{Discussion}\label{sec:conclusion}

\paragraph{Conclusion.}
In this paper, we proposed \acfp{bhnn}, which provide probabilistic, energy-consistent dynamics models that, unlike their \ac{gp} counterparts, scale to non-sparse datasets.
Their key ingredient is a Bayesian last layer on the learned Hamiltonian, whose exact posterior and noise level are fitted by a closed-form \ac{em} algorithm after standard network training, separating epistemic from aleatoric uncertainty in closed form.
Every posterior sample is a port-Hamiltonian system, and for fixed features, the model is an exact \ac{gpphs} with a learned finite-rank kernel.
In our experiments, this uncertainty quantification added less than $0.5\,\%$ to the training cost of a deterministic \ac{phnn} without loss in accuracy, recovered the noise level for $N\geq100$, and flagged out-of-distribution states through its epistemic uncertainty, while an exact \ac{gpphs} would require over $10^3$ times the training cost at $N=10^4$.

\paragraph{Limitations and outlook.}
Since the features are point estimates, the epistemic uncertainty is overconfident, so a calibration accounting for their uncertainty is a natural next step.
Learning from noisy trajectories, in learned coordinates~\citep{jin2022learning}, and with state-dependent $\boldsymbol{R}$ and $\boldsymbol{G}$~\citep{Roth.2025} would lift our modeling assumptions and enable evaluations on real systems.

Overall, \acp{bhnn} provide physically interpretable, probabilistic dynamics models, which can serve, for instance, stochastic control in non-sparse data applications.

\subsection*{Generative AI Use}

Generative AI tools were used to support various stages of the research. In the initial phase, \acp{llm} were utilized for inspiration, helping to explore methodological approaches and find existing works. In the development phase, coding agents served as programming assistants to aid tasks such as implementing algorithms, visualization, and debugging. \acp{llm} also supported the writing process, providing assistance with polishing the mathematical derivations and the manuscript for clarity, conciseness, and grammatical correctness. The authors reviewed and verified all AI-assisted content and take responsibility for the final content of the paper.

\acks{This research was supported in parts by the \textit{Kjell och Märta Beijer Foundation} and the \textit{Swedish Research Council (VR)} under the contract numbers 2021-04321 and 2025-04318, and the \textit{German Academic Scholarship Foundation (Studienstiftung des Deutschen Volkes)}.}

\bibliography{neurips2026,my}

	\clearpage % flush all main-text floats before the appendix
	\appendix
	    \setcounter{figure}{0}
    \setcounter{table}{0}
    \setcounter{equation}{0}
    \renewcommand{\thefigure}{A\arabic{figure}}
    \renewcommand{\theequation}{A\arabic{equation}}
    \renewcommand{\thetable}{A\arabic{table}}
    \renewcommand{\theHfigure}{A\arabic{figure}}
    \renewcommand{\theHtable}{A\arabic{table}}
    \renewcommand{\theHequation}{A\arabic{equation}}

    \onecolumn
    \pagenumbering{roman} 
    \mtcsettitle{parttoc}{} % Removes the "Contents" title from the part TOC
    \setcounter{secnumdepth}{-2} % Temporarily disable part numbering/labels
    \part{Appendix}              % This should now only print "Appendix"
    \parttoc
    \setcounter{secnumdepth}{3}  % Restore numbering for sections (A.1, A.2, etc.)

    \setcounter{page}{0 }

\newpage

%%%%%%%%%%%%%%%%%%%%%%%%%%%%%%%%%%%%%%%%%%%%%%%%%%%%%%
%%%%%%%%           METHOD DETAILS           %%%%%%%%%%
%%%%%%%%%%%%%%%%%%%%%%%%%%%%%%%%%%%%%%%%%%%%%%%%%%%%%%

\section{Method Details}\label{app:method_details} 

\subsection{Auxiliary results}\label{app:aux}

Two helper results are necessary for the derivation of the \ac{bhnn} \ac{elbo} and \ac{em} algorithm steps.

\begin{lemma}[KL divergence between Gaussians \citep{Rasmussen.2005}]\label{lem:kl}
The KL divergence between two Gaussians in closed form is from \citet{Rasmussen.2005}. For $p_1=\mathcal{N}(\boldsymbol{\mu}_1,\boldsymbol{K}_1)$ and $p_2=\mathcal{N}(\boldsymbol{\mu}_2,\boldsymbol{K}_2)$ on $\mathbb{R}^d$ with symmetric positive definite covariances $\boldsymbol{K}_1,\boldsymbol{K}_2$, the KL divergence is
\begin{equation}
    D_\mathrm{KL}(p_1\,\|\,p_2) = \tfrac{1}{2}\Bigl[\operatorname{tr}(\boldsymbol{K}_2^{-1}\boldsymbol{K}_1) - d + (\boldsymbol{\mu}_2-\boldsymbol{\mu}_1)^\top\boldsymbol{K}_2^{-1}(\boldsymbol{\mu}_2-\boldsymbol{\mu}_1) + \log\tfrac{\det\boldsymbol{K}_2}{\det\boldsymbol{K}_1}\Bigr].
\end{equation}
It is non-negative and zero if and only if $p_1=p_2$.
\end{lemma}

\begin{lemma}[Expected log-likelihood {\citep{Harrison.2024}}]\label{lem:ell}
\textup{This result is from \citet[Lemma~4]{Harrison.2024}. We state it in our notation.}

Let $q(\boldsymbol{w})=\mathcal{N}(\bar{\boldsymbol{w}},\boldsymbol{S})$ and $p(\boldsymbol{z}\mid\boldsymbol{A},\boldsymbol{w})=\mathcal{N}(\boldsymbol{z};\,\boldsymbol{A}\boldsymbol{w},\boldsymbol{\Sigma})$ with $\boldsymbol{z}\in\mathbb{R}^{2d_s}$, $\bar{\boldsymbol{w}},\boldsymbol{w}\in\mathbb{R}^{d_\varPhi}$, $\boldsymbol{A}\in\mathbb{R}^{2d_s\times d_\varPhi}$, $\boldsymbol{S}\in\mathbb{R}^{d_\varPhi\times d_\varPhi}$ and $\boldsymbol{\Sigma}\in\mathbb{R}^{2d_s\times 2d_s}$. Then
\begin{equation}\label{eq:app_lem_ell}
    \mathbb{E}_{q(\boldsymbol{w})}\bigl[\log p(\boldsymbol{z}\mid\boldsymbol{A},\boldsymbol{w})\bigr]
    = \log p(\boldsymbol{z}\mid\boldsymbol{A},\bar{\boldsymbol{w}}) - \tfrac12\operatorname{tr}\bigl(\boldsymbol{\Sigma}^{-1}\boldsymbol{A}\boldsymbol{S}\boldsymbol{A}^\top\bigr).
\end{equation}
\end{lemma}
\begin{proof}
We have
\begin{align}
    \mathbb{E}_{q(\boldsymbol{w})}\bigl[\log p(\boldsymbol{z}\mid\boldsymbol{A},\boldsymbol{w})\bigr]
    &= -\tfrac12\,\mathbb{E}_{q(\boldsymbol{w})}\Bigl[\log\det(2\pi\boldsymbol{\Sigma}) + (\boldsymbol{z}-\boldsymbol{A}\boldsymbol{w})^\top\boldsymbol{\Sigma}^{-1}(\boldsymbol{z}-\boldsymbol{A}\boldsymbol{w})\Bigr]\notag\\
    &= -\tfrac12\Bigl(\log\det(2\pi\boldsymbol{\Sigma}) + \mathbb{E}_{q(\boldsymbol{w})}\bigl[(\boldsymbol{z}-\boldsymbol{A}\boldsymbol{w})^\top\boldsymbol{\Sigma}^{-1}(\boldsymbol{z}-\boldsymbol{A}\boldsymbol{w})\bigr]\Bigr)\notag\\
    &= -\tfrac12\Bigl(\log\det(2\pi\boldsymbol{\Sigma}) + (\boldsymbol{z}-\boldsymbol{A}\bar{\boldsymbol{w}})^\top\boldsymbol{\Sigma}^{-1}(\boldsymbol{z}-\boldsymbol{A}\bar{\boldsymbol{w}}) + \operatorname{tr}\bigl(\boldsymbol{\Sigma}^{-1}\boldsymbol{A}\boldsymbol{S}\boldsymbol{A}^\top\bigr)\Bigr),\notag
\end{align}
where the last line follows from the fact that $\boldsymbol{z}-\boldsymbol{A}\boldsymbol{w}\sim\mathcal{N}(\boldsymbol{z}-\boldsymbol{A}\bar{\boldsymbol{w}},\,\boldsymbol{A}\boldsymbol{S}\boldsymbol{A}^\top)$. The first two terms form the desired log density.
\end{proof}

%%%%%%%%%%%%%%%%%%%%%%%%%%%%%%%%%%%%%%%%%%%%%%%%%%%%%%
%%%%%%%%              POSTERIOR             %%%%%%%%%%
%%%%%%%%%%%%%%%%%%%%%%%%%%%%%%%%%%%%%%%%%%%%%%%%%%%%%%

\subsection{Derivation of the Last-Layer Posterior}\label{app:posterior}

Throughout Appendices~\ref{app:posterior}--\ref{app:em}, the deterministic parameters $\boldsymbol{\theta}$ are fixed, and we omit them in the notation.
Since $\boldsymbol{\theta}$ also contains the parameters of $\boldsymbol{R}$ and $\boldsymbol{G}$, the design matrices $\boldsymbol{A}_n=\boldsymbol{A}(\boldsymbol{x}_n)$ and the pseudo-measurements $\boldsymbol{z}_n=\boldsymbol{o}_n-\boldsymbol{G}\boldsymbol{u}_n$ are then fixed functions of the data.
Given the weights, each pseudo-measurement follows $\boldsymbol{z}_n\mid\boldsymbol{w}\sim\mathcal{N}(\boldsymbol{A}_n\boldsymbol{w},\boldsymbol{\Sigma})$.
Since the noise is i.i.d.\ (Assumption~\ref{ass:noise}), the measurements are independent given $\boldsymbol{w}$, and the likelihood of the dataset is the product of the likelihoods of the individual measurements,
\begin{equation}
    p(\mathcal{D}\mid\boldsymbol{w},\boldsymbol{\Sigma}) = \prod_{n=1}^N\mathcal{N}\bigl(\boldsymbol{z}_n;\,\boldsymbol{A}_n\boldsymbol{w},\,\boldsymbol{\Sigma}\bigr).
\end{equation}
With the prior $p(\boldsymbol{w})=\mathcal{N}(\boldsymbol{w};\,\boldsymbol{0},\sigma_w^2\boldsymbol{I}_{d_\varPhi})$ from Sec.~\ref{sec:bll}, Bayes' theorem for our problem states
\begin{equation}
    \underbrace{p(\boldsymbol{w}\mid\mathcal{D},\boldsymbol{\Sigma})}_{\text{posterior}}
    = \frac{\overbrace{p(\mathcal{D}\mid\boldsymbol{w},\boldsymbol{\Sigma})}^{\text{likelihood}}\;\overbrace{p(\boldsymbol{w})}^{\text{prior}}}{\underbrace{p(\mathcal{D}\mid\boldsymbol{\Sigma})}_{\text{evidence}}}.
\end{equation}

Taking the logarithm and collecting all terms that are independent of $\boldsymbol{w}$, including the evidence, in a constant gives
\begin{equation}
    \log p(\boldsymbol{w}\mid\mathcal{D},\boldsymbol{\Sigma})
    = -\frac12\sum_{n=1}^N(\boldsymbol{z}_n-\boldsymbol{A}_n\boldsymbol{w})^\top\boldsymbol{\Sigma}^{-1}(\boldsymbol{z}_n-\boldsymbol{A}_n\boldsymbol{w})
    - \frac{1}{2\sigma_w^2}\boldsymbol{w}^\top\boldsymbol{w} + \mathrm{const}.
\end{equation}
Expanding the quadratic forms, the terms $\boldsymbol{z}_n^\top\boldsymbol{\Sigma}^{-1}\boldsymbol{z}_n$ are independent of $\boldsymbol{w}$ and join the constant.
Sorting the remaining terms into those quadratic and those linear in $\boldsymbol{w}$ yields
\begin{equation}
\begin{aligned}
    \log p(\boldsymbol{w}\mid\mathcal{D},\boldsymbol{\Sigma})
    &= -\frac12\boldsymbol{w}^\top\Bigl(\sigma_w^{-2}\boldsymbol{I}_{d_\varPhi} + \sum_{n=1}^N\boldsymbol{A}_n^\top\boldsymbol{\Sigma}^{-1}\boldsymbol{A}_n\Bigr)\boldsymbol{w}
    + \boldsymbol{w}^\top\sum_{n=1}^N\boldsymbol{A}_n^\top\boldsymbol{\Sigma}^{-1}\boldsymbol{z}_n + \mathrm{const.}\\
    &= -\frac12\boldsymbol{w}^\top\boldsymbol{S}^{-1}\boldsymbol{w} + \boldsymbol{w}^\top\boldsymbol{S}^{-1}\bar{\boldsymbol{w}} + \mathrm{const.},
\end{aligned}
\end{equation}
where the second line uses the definitions of $\boldsymbol{S}$ and $\bar{\boldsymbol{w}}$ in~\eqref{eq:posterior}. Expanding the log density of $\mathcal{N}(\bar{\boldsymbol{w}},\boldsymbol{S})$ gives the same dependence on $\boldsymbol{w}$ as the second line above,
\begin{equation}
    \log\mathcal{N}(\bar{\boldsymbol{w}},\boldsymbol{S}) =
    -\frac12(\boldsymbol{w}-\bar{\boldsymbol{w}})^\top\boldsymbol{S}^{-1}(\boldsymbol{w}-\bar{\boldsymbol{w}}) + \mathrm{const.}
    = -\frac12\boldsymbol{w}^\top\boldsymbol{S}^{-1}\boldsymbol{w} + \boldsymbol{w}^\top\boldsymbol{S}^{-1}\bar{\boldsymbol{w}} + \mathrm{const.},
\end{equation}
The log posterior and this log density therefore differ only by a constant. The posterior therefore is $\mathcal{N}(\bar{\boldsymbol{w}},\boldsymbol{S})$, which is~\eqref{eq:posterior}. This is the standard Bayesian linear regression posterior \citep[Sec.~3.3]{bishop2006pattern}, with the scalar noise precision replaced by $\boldsymbol{\Sigma}^{-1}$.

Equation~\eqref{eq:posterior} gives a good intuition about this result: the posterior precision $\boldsymbol{S}^{-1}$ is the prior precision plus one term per data point, in which output components with larger noise variance contribute less, i.e., the posterior interpolates between prior knowledge and evidence, with each observation's influence set by its reliability.

%%%%%%%%%%%%%%%%%%%%%%%%%%%%%%%%%%%%%%%%%%%%%%%%%%%%%%
%%%%%%%%               NEW ELBO                %%%%%%%
%%%%%%%%%%%%%%%%%%%%%%%%%%%%%%%%%%%%%%%%%%%%%%%%%%%%%%

\subsection{Derivation of the ELBO}\label{app:elbo}

To derive the \ac{elbo} and find its two forms, which are later used to derive the two \ac{em} steps, we follow \citet{Harrison.2024} and introduce a variational posterior distribution $q(\boldsymbol{w})=\mathcal{N}(\boldsymbol{w};\,\bar{\boldsymbol{w}},\boldsymbol{S})$, a Gaussian with free mean $\bar{\boldsymbol{w}}$ and covariance $\boldsymbol{S}$.
In this section, $\bar{\boldsymbol{w}}$ and $\boldsymbol{S}$ are not yet tied to the posterior~\eqref{eq:posterior}, but they are reused as the optimum of this variational distribution will turn out to be exactly the posterior distribution.

\paragraph{Decomposition of the log evidence.}
Solving Bayes' theorem from Appendix~\ref{app:posterior} for the evidence and taking the logarithm gives, for every $\boldsymbol{w}$,
\begin{equation*}
    \log p(\mathcal{D}\mid\boldsymbol{\Sigma})
    = \log p(\mathcal{D}\mid\boldsymbol{w},\boldsymbol{\Sigma}) + \log p(\boldsymbol{w}) - \log p(\boldsymbol{w}\mid\mathcal{D},\boldsymbol{\Sigma}).
\end{equation*}
Adding and subtracting $\log q(\boldsymbol{w})$ and grouping the terms yields
\begin{equation*}
    \log p(\mathcal{D}\mid\boldsymbol{\Sigma})
    = \log p(\mathcal{D}\mid\boldsymbol{w},\boldsymbol{\Sigma}) - \log\frac{q(\boldsymbol{w})}{p(\boldsymbol{w})} + \log\frac{q(\boldsymbol{w})}{p(\boldsymbol{w}\mid\mathcal{D},\boldsymbol{\Sigma})}.
\end{equation*}
The left-hand side does not depend on $\boldsymbol{w}$, so taking the expectation under $q$ leaves it unchanged.
On the right-hand side, the expectations of the two log ratios are \ac{kl} divergences, so
\begin{equation}\label{eq:app_evidence_decomp}
    \log p(\mathcal{D}\mid\boldsymbol{\Sigma})
    = \underbrace{\mathbb{E}_q\bigl[\log p(\mathcal{D}\mid\boldsymbol{w},\boldsymbol{\Sigma})\bigr] - D_\mathrm{KL}\bigl(q\,\|\,p(\boldsymbol{w})\bigr)}_{\mathrm{ELBO}(q,\boldsymbol{\Sigma})}
    + D_\mathrm{KL}\bigl(q\,\|\,p(\boldsymbol{w}\mid\mathcal{D},\boldsymbol{\Sigma})\bigr).
\end{equation}

\paragraph{Form \eqref{eq:elbo:I}: lower bound.}
Moving the last \ac{kl} divergence in~\eqref{eq:app_evidence_decomp} to the left-hand side gives form~\eqref{eq:elbo:I}.
By Lemma~\ref{lem:kl}, this divergence is non-negative, so the \ac{elbo} is a lower bound on the log evidence.
The gap between the two is exactly this divergence, which is zero if and only if $q$ equals the posterior.
Since the posterior is Gaussian (Appendix~\ref{app:posterior}), it belongs to the family of $q$, and the bound is tight for $q=p(\boldsymbol{w}\mid\mathcal{D},\boldsymbol{\Sigma})$.

\paragraph{Form \eqref{eq:elbo:II}: closed form.}
The \ac{elbo} as defined in~\eqref{eq:app_evidence_decomp} no longer contains the posterior, and both of its terms are available in closed form.
For the expected log-likelihood, the likelihood factorizes over the data (Appendix~\ref{app:posterior}), so its logarithm is a sum, and the expectation can be taken term by term.
Lemma~\ref{lem:ell} with $\boldsymbol{z}=\boldsymbol{z}_n$ and $\boldsymbol{A}=\boldsymbol{A}_n$ then gives
\begin{equation}\label{eq:app_ell}
\begin{split}
    \mathbb{E}_q\bigl[\log p(\mathcal{D}\mid\boldsymbol{w},\boldsymbol{\Sigma})\bigr]
    &= \sum_{n=1}^N\mathbb{E}_q\bigl[\log\mathcal{N}(\boldsymbol{z}_n;\,\boldsymbol{A}_n\boldsymbol{w},\boldsymbol{\Sigma})\bigr] \\
    &= \sum_{n=1}^N\Bigl(\log\mathcal{N}(\boldsymbol{z}_n;\,\boldsymbol{A}_n\bar{\boldsymbol{w}},\boldsymbol{\Sigma}) - \tfrac12\operatorname{tr}\bigl(\boldsymbol{\Sigma}^{-1}\boldsymbol{A}_n\boldsymbol{S}\boldsymbol{A}_n^\top\bigr)\Bigr).
\end{split}
\end{equation}
The first term is the data fit of the mean prediction.
The trace term is the expected spread of the predictions $\boldsymbol{A}_n\boldsymbol{w}$ under $q$, measured relative to the noise; it is the price of the weight uncertainty.
Inserting this into~\eqref{eq:app_evidence_decomp} gives form~\eqref{eq:elbo:II}.
The remaining \ac{kl} divergence to the prior follows from Lemma~\ref{lem:kl} with $p_1=q$ and the prior $p_2=p(\boldsymbol{w})=\mathcal{N}(\boldsymbol{0},\sigma_w^2\boldsymbol{I}_{d_\varPhi})$ from Sec.~\ref{sec:bll},
\begin{equation}\label{eq:app_kl}
    D_\mathrm{KL}\bigl(q\,\|\,p(\boldsymbol{w})\bigr)
    = \tfrac12\Bigl[\sigma_w^{-2}\operatorname{tr}(\boldsymbol{S}) + \sigma_w^{-2}\|\bar{\boldsymbol{w}}\|^2 - \log\det\boldsymbol{S} - d_\varPhi + d_\varPhi\log\sigma_w^2\Bigr].
\end{equation}
With~\eqref{eq:app_ell} and~\eqref{eq:app_kl}, the \ac{elbo} is an explicit function of $\bar{\boldsymbol{w}}$, $\boldsymbol{S}$, and $\boldsymbol{\Sigma}$.

%%%%%%%%%%%%%%%%%%%%%%%%%%%%%%%%%%%%%%%%%%%%%%%%%%%%%%
%%%%%%%%               EM-ALGO              %%%%%%%%%%
%%%%%%%%%%%%%%%%%%%%%%%%%%%%%%%%%%%%%%%%%%%%%%%%%%%%%%

\subsection{Derivation of the EM Algorithm}\label{app:em}

Phase~2 maximizes the objective $\mathcal{L}=\mathrm{ELBO}+\log p(\boldsymbol{\Sigma})$.

\paragraph{Noise prior.}
The M-step needs $\log p(\boldsymbol{\Sigma})$ as an explicit function of the noise variances.
For the inverse-Wishart prior on $2d_s\times2d_s$ matrices and diagonal $\boldsymbol{\Sigma}$, it decomposes over the components,
\begin{equation}\label{eq:app_iw}
    \log p(\boldsymbol{\Sigma}) = -\frac{\kappa}{2}\log\det\boldsymbol{\Sigma} - \frac{v}{2}\operatorname{tr}(\boldsymbol{\Sigma}^{-1}) + \mathrm{const.}
    = \sum_{i=1}^{2d_s}\Bigl(-\frac{\kappa}{2}\log\sigma_i^2 - \frac{v}{2\sigma_i^2}\Bigr) + \mathrm{const.},
\end{equation}
with $\kappa=\nu_0+2d_s+1$ as in~\eqref{eq:mstep}.
The constant is the normalizer of the prior and depends on neither $q$ nor $\boldsymbol{\Sigma}$.

\paragraph{Sufficient statistics.}
Both steps contain sums over the data.
For diagonal $\boldsymbol{\Sigma}$, these sums split into per-component terms, and the terms themselves depend neither on $q$ nor on $\boldsymbol{\Sigma}$.
With the rows $\boldsymbol{a}_{n,i}^\top$ of $\boldsymbol{A}_n$, writing the products row by row gives
$\boldsymbol{A}_n^\top\boldsymbol{\Sigma}^{-1}\boldsymbol{A}_n=\sum_i\sigma_i^{-2}\boldsymbol{a}_{n,i}\boldsymbol{a}_{n,i}^\top$ and
$\boldsymbol{A}_n^\top\boldsymbol{\Sigma}^{-1}\boldsymbol{z}_n=\sum_i\sigma_i^{-2}z_{n,i}\boldsymbol{a}_{n,i}$.
The data therefore enter only through the per-component sums
\begin{equation}\label{eq:app_stats}
    \boldsymbol{M}_i = \sum_{n=1}^N\boldsymbol{a}_{n,i}\boldsymbol{a}_{n,i}^\top,
    \qquad
    \boldsymbol{m}_i = \sum_{n=1}^N z_{n,i}\,\boldsymbol{a}_{n,i},
    \qquad
    c_i = \sum_{n=1}^N z_{n,i}^2,
    \qquad i=1,\dots,2d_s.
\end{equation}
They are computed once in a single pass over the data at cost $\mathcal{O}(Nd_sd_\varPhi^2)$.

\paragraph{E-step.}
For fixed $\boldsymbol{\Sigma}$, neither the log evidence in form~\eqref{eq:elbo:I} nor $\log p(\boldsymbol{\Sigma})$ depends on $q$, so maximizing $\mathcal{L}$ over $q$ amounts to minimizing $D_\mathrm{KL}\bigl(q\,\|\,p(\boldsymbol{w}\mid\mathcal{D},\boldsymbol{\Sigma})\bigr)$.
By Lemma~\ref{lem:kl}, this divergence is non-negative and zero if and only if $q$ equals the posterior.
Since the posterior is Gaussian (Appendix~\ref{app:posterior}), the maximizer is $q=\mathcal{N}(\bar{\boldsymbol{w}},\boldsymbol{S})$ with~\eqref{eq:posterior}, which in terms of the sufficient statistics reads
\begin{equation}\label{eq:app_estep}
    \boldsymbol{S}^{-1} = \sigma_w^{-2}\boldsymbol{I}_{d_\varPhi} + \sum_{i=1}^{2d_s}\sigma_i^{-2}\boldsymbol{M}_i,
    \qquad
    \bar{\boldsymbol{w}} = \boldsymbol{S}\sum_{i=1}^{2d_s}\sigma_i^{-2}\boldsymbol{m}_i.
\end{equation}
The divergence then vanishes, so after every E-step the bound~\eqref{eq:elbo:I} is tight. Using the sufficient statistics, the E-step cost becomes independent of $N$, it is $\mathcal{O}(d_sd_\varPhi^2+d_\varPhi^3)$ for summing the $2d_s$ matrices and inverting.

\paragraph{M-step.}
For fixed $q$, form~\eqref{eq:elbo:II} contains $\boldsymbol{\Sigma}$ only in the data-fit and spread terms, which for each data point read
\begin{equation*}
\begin{aligned}
    &\log\mathcal{N}(\boldsymbol{z}_n;\,\boldsymbol{A}_n\bar{\boldsymbol{w}},\boldsymbol{\Sigma}) - \tfrac12\operatorname{tr}\bigl(\boldsymbol{\Sigma}^{-1}\boldsymbol{A}_n\boldsymbol{S}\boldsymbol{A}_n^\top\bigr)\\
    &\qquad= -\frac12\log\det(2\pi\boldsymbol{\Sigma}) - \frac12(\boldsymbol{z}_n-\boldsymbol{A}_n\bar{\boldsymbol{w}})^\top\boldsymbol{\Sigma}^{-1}(\boldsymbol{z}_n-\boldsymbol{A}_n\bar{\boldsymbol{w}}) - \frac12\operatorname{tr}\bigl(\boldsymbol{\Sigma}^{-1}\boldsymbol{A}_n\boldsymbol{S}\boldsymbol{A}_n^\top\bigr).
\end{aligned}
\end{equation*}
For diagonal $\boldsymbol{\Sigma}$, all three terms split over the output components:
the log-determinant becomes $2d_s\log(2\pi)+\sum_i\log\sigma_i^2$,
the quadratic data-fit term becomes $\sum_i(z_{n,i}-\boldsymbol{a}_{n,i}^\top\bar{\boldsymbol{w}})^2/\sigma_i^2$,
and the trace term becomes $\sum_i\boldsymbol{a}_{n,i}^\top\boldsymbol{S}\boldsymbol{a}_{n,i}/\sigma_i^2$.
Summing over $n$, the numerators of component $i$ add up to $N\rho_i$ with the expected squared residual $\rho_i$ from~\eqref{eq:mstep},
\begin{equation}\label{eq:app_rho}
\begin{split}
    \rho_i &= \frac1N\sum_{n=1}^N\Bigl[\bigl(z_{n,i}-\boldsymbol{a}_{n,i}^\top\bar{\boldsymbol{w}}\bigr)^2 + \boldsymbol{a}_{n,i}^\top\boldsymbol{S}\,\boldsymbol{a}_{n,i}\Bigr]\\
    &= \frac1N\sum_{n=1}^N\Bigl[z_{n,i}^2 - 2z_{n,i}\boldsymbol{a}_{n,i}^\top\bar{\boldsymbol{w}} + \bar{\boldsymbol{w}}^\top\boldsymbol{a}_{n,i}\boldsymbol{a}_{n,i}^\top\bar{\boldsymbol{w}} + \operatorname{tr}\bigl(\boldsymbol{S}\boldsymbol{a}_{n,i}\boldsymbol{a}_{n,i}^\top\bigr)\Bigr]\\
    &= \frac1N\Bigl(c_i - 2\boldsymbol{m}_i^\top\bar{\boldsymbol{w}} + \bar{\boldsymbol{w}}^\top\boldsymbol{M}_i\bar{\boldsymbol{w}} + \operatorname{tr}(\boldsymbol{M}_i\boldsymbol{S})\Bigr).
\end{split}
\end{equation}
The second line expands the square and writes the quadratic form as a trace, $\boldsymbol{a}^\top\boldsymbol{S}\boldsymbol{a}=\operatorname{tr}(\boldsymbol{S}\boldsymbol{a}\boldsymbol{a}^\top)$.
Since the sum and the trace are linear, the sum over $n$ can then be moved onto the data terms, which gives the sufficient statistics~\eqref{eq:app_stats} in the third line.
This makes $\rho_i$ available in terms of the sufficient statistics, i.e., computable at a cost independent of $N$.

With $\rho_i$ and the noise prior~\eqref{eq:app_iw}, the objective $\mathcal{L}$ reads
\begin{equation*}
\begin{aligned}
    \mathcal{L}
    &= \underbrace{\sum_{i=1}^{2d_s}\Bigl(-\frac{N}{2}\log\sigma_i^2 - \frac{N\rho_i}{2\sigma_i^2}\Bigr)}_{\text{data fit and spread}}
    - \underbrace{D_\mathrm{KL}\bigl(q\,\|\,p(\boldsymbol{w})\bigr)}_{\text{regularization}}
    + \underbrace{\sum_{i=1}^{2d_s}\Bigl(-\frac{\kappa}{2}\log\sigma_i^2 - \frac{v}{2\sigma_i^2}\Bigr)}_{\text{noise prior}}
    + \mathrm{const.}\\
    &= \sum_{i=1}^{2d_s}\underbrace{\Bigl(-\frac{N+\kappa}{2}\log\sigma_i^2 - \frac{N\rho_i+v}{2\sigma_i^2}\Bigr)}_{=:\,f_i(\sigma_i^2)}
    - D_\mathrm{KL}\bigl(q\,\|\,p(\boldsymbol{w})\bigr) + \mathrm{const}.
\end{aligned}
\end{equation*}
The constant collects $-Nd_s\log(2\pi)$ and the normalizer of the inverse-Wishart prior, and the \ac{kl} divergence does not depend on $\boldsymbol{\Sigma}$.
For fixed $q$, $\mathcal{L}$ therefore decouples into one scalar function $f_i$ per noise variance.
Each $f_i$ depends only on its own noise variance, so the M-step maximizes the $2d_s$ functions separately.
Differentiating with respect to $\sigma_i^2$ gives
\begin{equation*}
    f_i'(\sigma_i^2)
    = -\frac{N+\kappa}{2\sigma_i^2} + \frac{N\rho_i+v}{2\sigma_i^4}
    = \frac{(N\rho_i+v)-(N+\kappa)\,\sigma_i^2}{2\sigma_i^4}.
\end{equation*}
Setting the derivative to zero and solving for $\sigma_i^2$ yields the single stationary point
\begin{equation*}
    \sigma_i^2 = \frac{N\rho_i+v}{N+\kappa},
\end{equation*}
which is positive, since $\rho_i\ge0$ as an average of squares and quadratic forms in $\boldsymbol{S}\succeq0$, and $v>0$.
Since the denominator $2\sigma_i^4$ is positive, $f_i'$ is positive below and negative above the stationary point, so $f_i$ increases up to it and decreases beyond it.
This stationary point is therefore the unique maximizer of $f_i$, which is the M-step~\eqref{eq:mstep} of the phase~2 \ac{em} algorithm.

The M-step can be read as a weighted average,
\begin{equation*}
    \sigma_i^2 = \frac{N}{N+\kappa}\,\rho_i + \frac{\kappa}{N+\kappa}\,\frac{v}{\kappa},
\end{equation*}
of the expected squared residual $\rho_i$ and the mode $v/\kappa$ of the inverse-Wishart prior.
With few data, the prior dominates; with many data, the estimate approaches $\rho_i$.
Since $\rho_i\ge0$, the noise variance is bounded below by $v/(N+\kappa)>0$, which excludes the degenerate solution $\sigma_i^2\to0$.

\paragraph{Complete algorithm.}
Algorithm~\ref{alg:training} summarizes the full two-phase training.
Phase~1 is standard deterministic \ac{phnn} training, after which $\boldsymbol{\theta}$ is frozen and the sufficient statistics~\eqref{eq:app_stats} are computed in a single pass over the data.
The noise is initialized by the M-step~\eqref{eq:mstep} with the phase-1 weights as mean and $\boldsymbol{S}=\boldsymbol{0}$, i.e., from the residuals of the deterministic \ac{phnn}, regularized by the noise prior.
E- and M-steps then alternate until the relative change of $\mathcal{L}$ falls below a tolerance; since $\mathcal{L}$ never decreases, this criterion is reached reliably.
A final E-step ensures that the returned posterior corresponds to the returned noise covariance.

\begin{algorithm2e}[h]
\caption{Training of the \ac{bhnn}}\label{alg:training}
\KwIn{data $\{(\boldsymbol{x}_n,\boldsymbol{u}_n,\boldsymbol{o}_n)\}_{n=1}^N$, $\sigma_w^2$, $v$, $\nu_0$, tolerance $\epsilon_{\mathrm{tol}}$}
\textbf{Phase 1:} train a deterministic \ac{phnn}; freeze $\boldsymbol{\theta}$\;
\textbf{Phase 2:} compute the sufficient statistics (Appendix~\ref{app:em})\;
initialize $\boldsymbol{\Sigma}$ by \eqref{eq:mstep} with $\bar{\boldsymbol{w}}$ from phase~1 and $\boldsymbol{S}=\boldsymbol{0}$\;
\Repeat{$|\mathcal{L}^{(t+1)}-\mathcal{L}^{(t)}|\le\epsilon_{\mathrm{tol}}\max(1,|\mathcal{L}^{(t+1)}|)$}{
    E-step: $q\leftarrow$ posterior \eqref{eq:posterior}\;
    M-step: $\boldsymbol{\Sigma}\leftarrow$ \eqref{eq:mstep}\;
}
E-step \tcp*{posterior for the returned $\boldsymbol{\Sigma}$}
\KwOut{$\boldsymbol{\theta}$, $q(\boldsymbol{w})=\mathcal{N}(\bar{\boldsymbol{w}},\boldsymbol{S})$, $\boldsymbol{\Sigma}$}
\end{algorithm2e}

%%%%%%%%%%%%%%%%%%%%%%%%%%%%%%%%%%%%%%%%%%%%%%%%%%%%%%
%%%%%%%%            Joint Training          %%%%%%%%%%
%%%%%%%%%%%%%%%%%%%%%%%%%%%%%%%%%%%%%%%%%%%%%%%%%%%%%%

\subsection{Joint Training}\label{app:joint_training}

The alternative to the post-training approach we use throughout this work is joint gradient-based training of $\boldsymbol{\theta}$, $\bar{\boldsymbol{w}}$, $\boldsymbol{S}$, and $\boldsymbol{\Sigma}$ on the \ac{elbo} objective with \ac{map} estimation, the second training method for \acp{vbll} proposed by \citet{Harrison.2024}.
It is applicable to the \ac{bhnn} as well, but in preliminary experiments it yielded less reliable uncertainty than post-training, with many weights remaining at their prior.

We compared both methods on the magnet oscillator with $N=500$ and noise $\sigma=0.1$, and the same data, initialization, and minibatches over $10$ seeds, so that only the training method differs.
For joint training, we report the checkpoint with the lowest validation \ac{mse}, for post-training, the lowest validation \ac{mse} checkpoint is used to apply phase~2.

\begin{table}[h]
    \centering\footnotesize
    \caption{Post- versus joint training of the \ac{bhnn}, medians over 10 seeds. HNN denotes the deterministic first phase of post-training. Uncertainty is epistemic only, evaluated against noise-free test derivatives. The nRMSE divides each dimension's error by the standard deviation of its clean test targets. A weight counts as at its prior if $S_{jj}/\sigma_w^2\ge0.99$.}
    \label{tab:joint_training}
    \begin{tabular}{lcccccc}
        \toprule
        & \multicolumn{3}{c}{width 128} & \multicolumn{3}{c}{width 16}\\
        & HNN & post & joint & HNN & post & joint \\
        \midrule
        RMSE & 0.039 & 0.034 & 0.026 & 0.037 & 0.035 & 0.030 \\
        nRMSE & 1.17\,\% & 1.03\,\% & 0.80\,\% & 1.11\,\% & 1.05\,\% & 0.93\,\% \\
        95\,\% coverage & & 75\,\% & 58\,\% & & 60\,\% & 51\,\% \\
        NLL & & $-1.63$ & $-0.32$ & & $-0.43$ & $1.43$ \\
        weights at prior & & 16\,\% & 45\,\% & & 0\,\% & 9\,\% \\
        \bottomrule
    \end{tabular}
\end{table}

All training methods, the \ac{mse}-based \ac{hnn} and post-training \ac{bhnn} and the \ac{elbo}-based joint training \ac{bhnn} reach similar accuracy (Table~\ref{tab:joint_training}).
Joint training, however, is more overconfident, with lower coverage and higher NLL in all $10$ seeds for both widths.
It also leaves more weights at their prior, i.e., uninformed by the data: $45\,\%$ compared with $16\,\%$ for post-training at width~$128$.
The learned features thus use fewer of the available weights, which is a likely cause of the overconfidence, but we did not investigate this further.
Together with the advantages discussed in Sec.~\ref{sec:em}, especially the theoretical guarantees, this motivates post-training for the \ac{bhnn}.

%%%%%%%%%%%%%%%%%%%%%%%%%%%%%%%%%%%%%%%%%%%%%%%%%%%%%%
%%%%%%%%               PROOFS               %%%%%%%%%%
%%%%%%%%%%%%%%%%%%%%%%%%%%%%%%%%%%%%%%%%%%%%%%%%%%%%%%

\section{Proofs}\label{app:proofs} 

\subsection{Proof of Proposition~\ref{prop:structure}}\label{app:power_balance_proof}

By the chain rule, $\tfrac{\mathrm{d}}{\mathrm{d}t}\tilde{H} = \nabla_{\boldsymbol{x}}\tilde{H}^\top\dot{\boldsymbol{x}}$.
Inserting the dynamics~\eqref{eq:phnn}, the $\boldsymbol{J}$-term vanishes since $\boldsymbol{J}=-\boldsymbol{J}^\top$, the input term equals $\boldsymbol{y}^\top\boldsymbol{u}$, and the dissipated power $\nabla_{\boldsymbol{x}}\tilde{H}^\top\boldsymbol{R}\nabla_{\boldsymbol{x}}\tilde{H}$ is non-negative since $\boldsymbol{R}=\boldsymbol{L}\boldsymbol{L}^\top\succeq0$.
On the compact set $\mathcal{X}$, the continuous function $\tilde{H}$ attains its minimum, so $\tilde{H}-\min_{\mathcal{X}}\tilde{H}\ge0$ is a valid storage function there, and~\eqref{eq:power_balance} is the passivity inequality.

\subsection{Proof of Proposition~\ref{prop:gp_equivalence}}\label{app:gp_equivalence_proof}

Both models are zero-mean Gaussian in $H$, $\boldsymbol{f}$, and the data, so it suffices to show that their covariances agree.
We first state the covariances of the \ac{gpphs}, then show that the \ac{bhnn} yields the same ones for the kernel $k_\varPhi$ of Proposition~\ref{prop:gp_equivalence}, and finally conclude that the posteriors and the evidence coincide.

As in the previous appendices, $\boldsymbol{\theta}$ is fixed, so $\boldsymbol{J}_R$, $\boldsymbol{G}$, $\boldsymbol{\varPhi}$, and $\boldsymbol{A}$ are fixed, and so is $\boldsymbol{\Sigma}$.

\paragraph{The GP-PHS.}
The \ac{gpphs} of \citet{Beckers.2022} places the prior $H\sim\mathcal{GP}(0,k_H)$ with a differentiable kernel $k_H$, typically the squared exponential, on the Hamiltonian and models the pseudo-measurements as $\boldsymbol{z}_n=\boldsymbol{f}(\boldsymbol{x}_n)+\boldsymbol{\varepsilon}_n$ with $\boldsymbol{f}=\boldsymbol{J}_R\nabla_{\boldsymbol{x}}H$ and noise $\boldsymbol{\varepsilon}_n\sim\mathcal{N}(\boldsymbol{0},\boldsymbol{\Sigma})$ independent of $H$.
Since $\boldsymbol{f}$ is obtained from $H$ by a linear operator, $H$ and $\boldsymbol{f}$ are jointly Gaussian processes with zero mean, provided $k_H$ is differentiable in both arguments.
Their covariances follow by applying the operator to the kernel,
\begin{equation}\label{eq:app_gpphs_cov}
\begin{aligned}
    \operatorname{Cov}[H(\boldsymbol{x}),H(\boldsymbol{x}')] &= k_H(\boldsymbol{x},\boldsymbol{x}'),\\
    \operatorname{Cov}[\boldsymbol{f}(\boldsymbol{x}),H(\boldsymbol{x}')] &= \boldsymbol{J}_R\nabla_{\boldsymbol{x}}k_H(\boldsymbol{x},\boldsymbol{x}'),\\
    \operatorname{Cov}[\boldsymbol{f}(\boldsymbol{x}),\boldsymbol{f}(\boldsymbol{x}')] &= \boldsymbol{J}_R\nabla_{\boldsymbol{x}}\nabla_{\boldsymbol{x}'}^\top k_H(\boldsymbol{x},\boldsymbol{x}')\boldsymbol{J}_R^\top = \boldsymbol{k}_{\mathrm{phs}}(\boldsymbol{x},\boldsymbol{x}').
\end{aligned}
\end{equation}

\paragraph{Equal joint distributions.}
In the \ac{bhnn}, the Hamiltonian is $H(\boldsymbol{x})=\boldsymbol{\varPhi}(\boldsymbol{x})^\top\boldsymbol{w}$ with the feature extractor $\boldsymbol{\varPhi}=(\varPhi_1,\dots,\varPhi_{d_\varPhi})^\top\colon\mathbb{R}^{2d_s}\to\mathbb{R}^{d_\varPhi}$, and the dynamics are $\boldsymbol{f}(\boldsymbol{x})=\boldsymbol{A}(\boldsymbol{x})\boldsymbol{w}=\boldsymbol{J}_R\boldsymbol{\varPsi}(\boldsymbol{x})\boldsymbol{w}$.
Both are linear in the weights $\boldsymbol{w}\sim\mathcal{N}(\boldsymbol{0},\sigma_w^2\boldsymbol{I}_{d_\varPhi})$, so any finite collection of their values is jointly Gaussian with zero mean, and since $\operatorname{Cov}[\boldsymbol{B}\boldsymbol{w},\boldsymbol{C}\boldsymbol{w}]=\sigma_w^2\boldsymbol{B}\boldsymbol{C}^\top$ for any matrices $\boldsymbol{B}$, $\boldsymbol{C}$, their covariances are
\begin{equation}\label{eq:app_bhnn_cov}
\begin{aligned}
    \operatorname{Cov}[H(\boldsymbol{x}),H(\boldsymbol{x}')] &= \sigma_w^2\boldsymbol{\varPhi}(\boldsymbol{x})^\top\boldsymbol{\varPhi}(\boldsymbol{x}'),\\
    \operatorname{Cov}[\boldsymbol{f}(\boldsymbol{x}),H(\boldsymbol{x}')] &= \sigma_w^2\boldsymbol{J}_R\boldsymbol{\varPsi}(\boldsymbol{x})\boldsymbol{\varPhi}(\boldsymbol{x}'),\\
    \operatorname{Cov}[\boldsymbol{f}(\boldsymbol{x}),\boldsymbol{f}(\boldsymbol{x}')] &= \sigma_w^2\boldsymbol{J}_R\boldsymbol{\varPsi}(\boldsymbol{x})\boldsymbol{\varPsi}(\boldsymbol{x}')^\top\boldsymbol{J}_R^\top.
\end{aligned}
\end{equation}
Now consider the \ac{gpphs} with, in place of a generic kernel $k_H$ such as the squared exponential, the finite-rank kernel
\begin{equation}\label{eq:app_kphi}
    k_\varPhi(\boldsymbol{x},\boldsymbol{x}')
    = \sigma_w^2\boldsymbol{\varPhi}(\boldsymbol{x})^\top\boldsymbol{\varPhi}(\boldsymbol{x}')
    = \sigma_w^2\sum_{l=1}^{d_\varPhi}\varPhi_l(\boldsymbol{x})\varPhi_l(\boldsymbol{x}').
\end{equation}

It is differentiable because $\boldsymbol{\varPhi}$ is, and since each term is a product of a function of $\boldsymbol{x}$ and a function of $\boldsymbol{x}'$, differentiating term by term gives, with $\boldsymbol{\varPsi}=[\nabla_{\boldsymbol{x}}\varPhi_1,\dots,\nabla_{\boldsymbol{x}}\varPhi_{d_\varPhi}]$,
\begin{equation*}
    \nabla_{\boldsymbol{x}}k_\varPhi(\boldsymbol{x},\boldsymbol{x}') = \sigma_w^2\boldsymbol{\varPsi}(\boldsymbol{x})\boldsymbol{\varPhi}(\boldsymbol{x}'),
    \qquad
    \nabla_{\boldsymbol{x}}\nabla_{\boldsymbol{x}'}^\top k_\varPhi(\boldsymbol{x},\boldsymbol{x}') = \sigma_w^2\boldsymbol{\varPsi}(\boldsymbol{x})\boldsymbol{\varPsi}(\boldsymbol{x}')^\top.
\end{equation*}
Inserted into~\eqref{eq:app_gpphs_cov} with $k_H=k_\varPhi$, these give exactly the covariances~\eqref{eq:app_bhnn_cov} of the \ac{bhnn}.
Zero-mean Gaussian processes with equal covariance functions, including the cross-covariance between $H$ and $\boldsymbol{f}$, have the same finite-dimensional distributions.
Hence, for the kernel $k_\varPhi$ and the same noise $\boldsymbol{\varepsilon}_n\sim\mathcal{N}(\boldsymbol{0},\boldsymbol{\Sigma})$, the \ac{gpphs} and the \ac{bhnn} define the same joint distribution of $H$, $\boldsymbol{f}$, and the data.
The equivalence is specific to $k_\varPhi$: a \ac{gpphs} with an infinite-rank kernel, such as the squared exponential, is not of this form.

\paragraph{Posteriors and evidence.}
Equal joint distributions imply equal conditional distributions given the data and equal marginal distributions of the data.
The predictive distributions and the evidence of the \ac{gpphs} with the kernel $k_\varPhi$ are therefore those of the \ac{bhnn}: the predictive distributions of the dynamics~\eqref{eq:pred} and of the Hamiltonian (Sec.~\ref{sec:bll}), which follow from the posterior~\eqref{eq:posterior} because $H$ and $\boldsymbol{f}$ are linear in $\boldsymbol{w}$, and the evidence $p(\mathcal{D}\mid\boldsymbol{\theta},\boldsymbol{\Sigma})$ of Sec.~\ref{sec:elbo}.
The two models differ only in how they compute these distributions: the \ac{gpphs} conditions on the data in function space, which requires inverting a $2d_sN\times2d_sN$ kernel matrix, whereas the \ac{bhnn} conditions in weight space through the $d_\varPhi\times d_\varPhi$ posterior covariance $\boldsymbol{S}$.

In summary, the \ac{gpphs} with the kernel $k_\varPhi$ and the \ac{bhnn} define the same joint distribution of $H$, $\boldsymbol{f}$, and the data, so their predictive distributions of the dynamics and the Hamiltonian, and their evidence, coincide.
\hfill$\square$

%%%%%%%%%%%%%%%%%%%%%%%%%%%%%%%%%%%%%%%%%%%%%%%%%%%%%%
%%%%%%%%             EXPERIMENTS            %%%%%%%%%%
%%%%%%%%%%%%%%%%%%%%%%%%%%%%%%%%%%%%%%%%%%%%%%%%%%%%%%

\section{Experiment Details}\label{app:experiment_details}

This appendix gives the test systems and data generation (App.~\ref{app:experiment_tasks}), the training setup of the \ac{bhnn} (App.~\ref{app:experiment_setup}), the comparison methods (App.~\ref{app:experiment_comparison_methods}), and the evaluation metrics (App.~\ref{app:experiment_metrics}). Table~\ref{tab:protocol} summarizes the protocol of every figure.

\subsection{Test Systems and Data Generation}\label{app:experiment_tasks}

All systems are given in canonical coordinates $\boldsymbol{x}=(\boldsymbol{q},\boldsymbol{p})$, with positions $\boldsymbol{q}$ and corresponding momenta $\boldsymbol{p}$, so $\boldsymbol{J}$ is canonical (Assumption~\ref{ass:structure}).

\begin{figure}[t]
   \centering
   \footnotesize
   \def\svgwidth{\textwidth}
   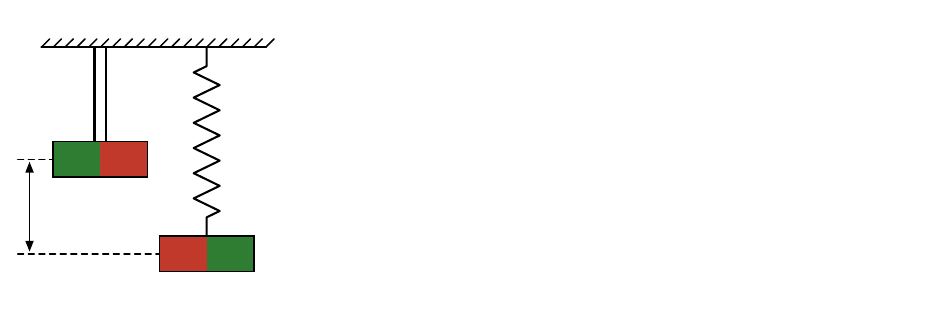
   \caption{Test systems: (a) magnet oscillator, (b) chain of $d_s$ mass--spring oscillators, (c) damped and actuated double pendulum.}
   \label{fig:systems}
\end{figure}

\paragraph{Magnet oscillator.}
The magnet oscillator of \citet{Li.2024b} has the Hamiltonian
\begin{equation}\label{eq:app_magnet_osc}
    H(q,p) = \frac{p^2}{2m} + \frac{k}{2}q^2 + b\cos q
\end{equation}
with $m=1$, $k=1$, and $b=2$. Its potential has an unstable equilibrium at $q=0$ and two stable equilibria at $q=\pm q^*$, where $q^*\approx1.895$ solves $kq=b\sin q$. The example of \citet{Li.2024b} additionally includes damping and a sinusoidal input, both of which we remove, so that $\boldsymbol{R}=\boldsymbol{0}$ and $\boldsymbol{G}=\boldsymbol{0}$.

\paragraph{Mass--spring chains.}
The chain consists of $d_s$ unit masses, the first of which is attached to a wall, connected by unit springs, with a free end. Since the masses and spring constants all equal $1$, the system's Hamiltonian is
\begin{equation}\label{eq:app_mass_spring}
    H(\boldsymbol{q},\boldsymbol{p}) = \sum_{i=1}^{d_s}\frac{p_i^2}{2} + \sum_{i=1}^{d_s}\frac12(q_i-q_{i-1})^2,
    \qquad q_0=0.
\end{equation}
The chains are conservative and unactuated, i.e., $\boldsymbol{R}=\boldsymbol{0}$ and $\boldsymbol{G}=\boldsymbol{0}$.

\paragraph{Damped and actuated double pendulum.}
With absolute angles $\boldsymbol{q}=(\vartheta_1,\vartheta_2)$, canonical momenta $\boldsymbol{p}$, and $\Delta=\vartheta_1-\vartheta_2$, the double pendulum with $m_1=m_2=l_1=l_2=1$ has the Hamiltonian
\begin{equation}\label{eq:app_dbl_pend}
    H(\boldsymbol{q},\boldsymbol{p}) = \frac{p_1^2+2p_2^2-2p_1p_2\cos(\vartheta_1-\vartheta_2)}{2\,(1+\sin^2(\vartheta_1-\vartheta_2))} - 2g\cos\vartheta_1 - g\cos\vartheta_2,
\end{equation}
with $g=9.81$. Viscous damping acts on the absolute angular velocities $\dot{\vartheta}_i=\partial H/\partial p_i$ with $c_1=c_2=0.1$, i.e., $\boldsymbol{R}=\operatorname{diag}(0,0,c_1,c_2)$, and the input is a torque on the first link, i.e., $\boldsymbol{G}=(0,0,1,0)^\top$, which is limited to $u\in[-5,5]$.
The momentum box (Table~\ref{tab:protocol}) is larger than for the other systems, since the chaotic trajectories have energies (measured relative to the stable equilibrium as $H(\boldsymbol{x})-H(\boldsymbol{0})$) between $25$ and $60$, around the maximum of the potential energy at $58.9$, and would otherwise leave it.

\paragraph{Data generation.}
Training states are sampled uniformly from the state boxes in Table~\ref{tab:protocol}. The targets are the analytical derivatives $\dot{\boldsymbol{x}}$ with additive i.i.d.\ Gaussian noise of the stated standard deviation per component. For relative noise, the standard deviation of each component is the stated fraction of the standard deviation of the clean derivatives in that component. Test states are sampled uniformly from the same box, and their targets are noise-free.

\subsection{Training Setup}\label{app:experiment_setup}

The final protocol per figure is displayed in Table~\ref{tab:protocol}.

\paragraph{Architecture.}
The Hamiltonian of the \ac{bhnn} is an \ac{mlp} with two hidden layers of equal width and softplus activations, which are twice differentiable as required in Sec.~\ref{sec:phnn}. The second hidden layer provides the features $\boldsymbol{\varPhi}$, so $d_\varPhi$ equals the layer width. Weights are initialized Glorot-uniform, and biases at zero.

\paragraph{Phase 1. Shared by deterministic models.}
Phase~1 minimizes the \ac{mse} over minibatches of size $64$ in float32 with Adam (optax defaults, $\beta_1=0.9$, $\beta_2=0.999$, $\epsilon=10^{-8}$) and no gradient clipping. The learning rate decays by a cosine schedule without warmup from $10^{-3}$ to $10^{-5}$ over all steps, the training runs for 3000 epochs. An 80/20 percent train/validation split is used and validation is done every 100 steps. The best-validation checkpoint is selected after training. Every experiment is run on 10 seeds over data and noise sampling and model initialization.

\paragraph{Phase 2.}
For the priors on $\boldsymbol{w}$ and $\boldsymbol{\Sigma}$ we use $\sigma_w^2=1$, $v=10^{-3}$, and $\nu_0=2d_s+2$. 
This $\nu_0$ is the smallest integer for which the inverse-Wishart prior on the $2d_s\times2d_s$ matrix $\boldsymbol{\Sigma}$ has a finite mean, $v\boldsymbol{I}/(\nu_0-2d_s-1)=v\boldsymbol{I}$, so it is the least informative choice.
The \ac{em} algorithm (Alg.~\ref{alg:training}) runs in float64 with a dense posterior covariance on the fitting states and stops at the relative tolerance $\epsilon_{\mathrm{tol}}=10^{-12}$, with at most $1000$ iterations. It converged in at most 32 iterations in all runs, and in fewer for larger $N$, e.g., with a median of 18 iterations at $N=50$ and 3 at $N=10^4$ on the magnet oscillator.

For the double pendulum, the setup deviates in four points: the angles enter the network as $(\cos\vartheta_i,\sin\vartheta_i)$, which makes the learned Hamiltonian periodic by construction, all models are trained for $10^6$ Adam steps with batch size $128$, and only $5\,\%$ of the data is held out for validation.

\begin{table}[tb]
    \centering\footnotesize
    \caption{Protocol per figure. $N_{\mathrm{fit}}$ is the number of states used for fitting the neural models; the \ac{gpphs} uses all $N$ states. \acp{gpphs} are only trained up to $N\leq500$ and only for $2d_s=2$ due to implementation limitations. Noise is the standard deviation per component, relative noise is a fraction of the per-component std of the clean derivatives.}
    \label{tab:protocol}
    \setlength{\tabcolsep}{4pt}
    \begin{tabular}{llllllc}
        \toprule
        Figure & System & $N$ ($N_{\mathrm{fit}}$) & State box & Noise & $d_\varPhi$ & Shown Seeds \\
        \midrule
        \ref{fig:probabilistic_energy}, full & magnet & $500$ ($400$) & $[-5,5]^2$ & $1\,\%$ rel. & $128$ & 1 \\
        \ref{fig:probabilistic_energy}, half & magnet & $500$ ($400$) & $[-5,0]\times[-5,5]$ & $1\,\%$ rel. & $128$ & 1 \\
        \ref{fig:uq_characteristics}A, left & magnet & $500$ ($400$) & $[-5,5]^2$ & $0.05$--$1$ & 128 & 10 \\
        \ref{fig:uq_characteristics}A, right & magnet & $50$--$5000$ ($0.8N$)
        & $[-5,5]^2$ & $0.1$ & $128$ & 10 \\
        \ref{fig:uq_characteristics}B & magnet & $50$--$5000$ ($0.8N$)
        & $[-5,5]^2$ & $0.1$ & $128$ & 10 \\
        \ref{fig:uq_characteristics}C & magnet & $500$ ($400$) & $[-5,5]^2\setminus\{|q|<1\}$ & $0.1$ & $128$ & 1 \\
        \ref{fig:performance_and_cost}, over $N$ & magnet & $50$--$10^4$ ($0.8N$) & $[-5,5]^2$ & $0.1$ & $128$ & 10 \\
        \ref{fig:performance_and_cost}, over $d_s$ & chains & $500d_s$ ($0.8N$) & $[-3,3]^{2d_s}$ & $0.1$ & $128$ & 10 \\
        \ref{fig:pendulum} & dbl.\ pendulum & $500$--$10^4$ & $[-\pi,\pi]^2\times[-15,15]^2$ & $1\,\%$ rel. & $128$ & 10 \\
        \bottomrule
    \end{tabular}
\end{table}

\subsection{Comparison Methods}\label{app:experiment_comparison_methods}

\paragraph{HNN, NODE, and VBLL.}
The \ac{hnn} is the \ac{bhnn} after phase~1, i.e., with identical features and point-estimate weights. The \ac{node} is an \ac{mlp} of the same architecture that predicts $\dot{\boldsymbol{x}}\in\mathbb{R}^{2d_s}$ directly and is trained like phase~1. The \ac{vbll} model fits a Bayesian output layer on the frozen \ac{node} features $\boldsymbol{\varPhi}$.
Unlike in the \ac{bhnn}, each output component $i$ has its own weight vector $\boldsymbol{w}_i$, and stacking them into one vector $\tilde{\boldsymbol{w}}$ gives the regression of Sec.~\ref{sec:bll} with the design matrices
\begin{equation*}
    \boldsymbol{A}_n=\boldsymbol{I}_{2d_s}\otimes\boldsymbol{\varPhi}(\boldsymbol{x}_n)^\top,
\end{equation*}
so that phase~2 can be solved using the same algorithm.

\paragraph{GP-PHS.}
We use PyGpPhs~\citep{Li.2024b}\footnote{\url{https://github.com/Beckers-Lab/PyGpPhs}} which puts a squared exponential kernel on the Hamiltonian. The \ac{gpphs} uses all $N$ states without a validation split, in float64. We use a time limit of $240\,$min per fit.
Since PyGpPhs returns only the posterior mean, we compute the epistemic posterior covariance from the fitted kernel,
\begin{equation*}
    \operatorname{Cov}[\boldsymbol{f}(\boldsymbol{x}_*)\mid\mathcal{D}] = \boldsymbol{k}_{\mathrm{phs}}(\boldsymbol{x}_*,\boldsymbol{x}_*) - \boldsymbol{K}_*^\top\bigl(\boldsymbol{K}+\sigma_{\mathrm{GP}}^2\boldsymbol{I}\bigr)^{-1}\boldsymbol{K}_*,
\end{equation*}
where $\boldsymbol{K}$ is the Gram matrix of $\boldsymbol{k}_{\mathrm{phs}}$ at the training states and $\boldsymbol{K}_*$ stacks $\boldsymbol{k}_{\mathrm{phs}}(\boldsymbol{x}_n,\boldsymbol{x}_*)$.
PyGpPhs supports only $d_s=1$.
Several choices favor the \ac{gpphs} in the comparison: it uses all $N$ states while the neural models fit on $80\,\%$ of them, its cost is counted with the number of likelihood evaluations actually made, even when the iteration cap ended the optimization early, and its prediction cost is counted for an efficient exact \ac{gp} rather than for the package's implementation (App.~\ref{app:experiment_metrics}).

\subsection{Evaluation Metrics}\label{app:experiment_metrics}

\paragraph{Accuracy.}
Accuracy is measured by the normalized \ac{mse} of the predictive mean $\boldsymbol{\mu}_n$, or of the point prediction for the deterministic models, against the noise-free derivatives $\dot{\boldsymbol{x}}_n$ at $N_{\mathrm{t}}$ test states. Each output component is normalized by the variance of its clean test derivatives, so that all components contribute equally regardless of their scale,
\begin{equation*}
    \mathrm{NMSE} = \frac{1}{2d_s}\sum_{i=1}^{2d_s}\frac{\frac{1}{N_{\mathrm{t}}}\sum_{n=1}^{N_{\mathrm{t}}}(\mu_{n,i}-\dot{x}_{n,i})^2}{\operatorname{Var}_n[\dot{x}_{n,i}]},
\end{equation*}
where $\operatorname{Var}_n$ is the empirical variance over the test states.

\paragraph{Aleatoric uncertainty.}
We compare the learned noise standard deviation $\sigma_i$ with the realized standard deviation $s_i$ of the noise drawn for the training data and report their ratio $\frac{1}{2d_s}\sum_{i=1}^{2d_s}\sigma_i/s_i$.

\paragraph{Epistemic calibration.}
Including the aleatoric part would mainly re-test the noise estimate wherever the epistemic part is small, so we evaluate the epistemic part of~\eqref{eq:pred} alone, i.e., the covariance $\boldsymbol{A}_n\boldsymbol{S}\boldsymbol{A}_n^\top$ with $\boldsymbol{A}_n=\boldsymbol{A}(\boldsymbol{x}_n)$, against the noise-free derivatives. For the \ac{gpphs}, we use its epistemic posterior covariance (Appendix~\ref{app:experiment_comparison_methods}).
For a nominal level $\alpha$, e.g., $\alpha=0.9$, each predicted component defines a central interval $\mu\pm z\,\sigma_e$ that should contain the true derivative with probability $\alpha$, where $z$ is the corresponding standard normal quantile.
The coverage is the fraction of all test states and output components for which the true derivative actually lies in this interval.
A calibrated model has coverage equal to $\alpha$ at every level, coverage below $\alpha$ indicates overconfidence, and coverage above $\alpha$ underconfidence.
We evaluate the levels $\alpha=0.01,0.02,\dots,0.99$ and summarize the calibration curve by the maximum calibration error (max.~CE), the largest absolute difference between coverage and $\alpha$ over these levels.

The tempered \ac{bhnn}, which is used as a diagnostic in the epistemic calibration evaluation, keeps the trained features
$\boldsymbol{\theta}$ and repeats phase~2 for the tuned \ac{elbo}-based objective
\begin{equation}
    \mathcal{L}_T
    = \mathbb{E}_{q(\boldsymbol{w})}\bigl[\log p(\mathcal{D}\mid\boldsymbol{w},\boldsymbol{\theta},\boldsymbol{\Sigma})\bigr]
    + \textcolor{blue}{\tau}\Bigl(- D_\mathrm{KL}\bigl(q(\boldsymbol{w})\,\|\,p(\boldsymbol{w})\bigr) + \log p(\boldsymbol{\Sigma})\Bigr),
\end{equation}
which is $\mathcal{L}$ with form~\eqref{eq:elbo:II} for $\tau=1$. It yields similar closed-form maximizers for E-step and M-step and the optimal tempering factor $\tau$ is chosen as the one minimizing the \ac{nll} of the
clean validation derivatives under the epistemic predictive distribution.

\paragraph{Computational cost.}
Training FLOPs of the neural models are obtained from XLA's cost analysis of one compiled training step, multiplied by the number of steps, plus the validation checks; compilation is excluded.
For phase~2, the design matrices are counted by XLA, the sufficient statistics analytically with $2N\cdot2d_s\cdot d_\varPhi(d_\varPhi+1)$, and each \ac{em} iteration with $2d_sd_\varPhi^2+2d_\varPhi^3+4d_s(4d_\varPhi^2+2d_\varPhi)$.
Phase~2 accounts for, e.g., about $0.03\,\%$ of the training FLOPs,  at $N=2000$ on the magnet oscillator or about $0.5\,\%$ at $N=100$, and the \ac{hnn} is charged the phase-1 share of the same run.
Prediction FLOPs per query of the neural models are counted by XLA, and their model size is the size of the stored model on disk, $0.137\,$MB for the \ac{bhnn} and $0.07\,$MB for the \ac{hnn} at $d_\varPhi=128$.
The cost of the \ac{gpphs} is detailed in Remark~\ref{rem:gp_projection}.

\begin{remark}[Cost of the GP-PHS]\label{rem:gp_projection}
All GP-PHS costs are counted analytically and are measured where the GP-PHS can be fitted, i.e., for $N\le500$ and $2d_s=2$, since exact training becomes impractical beyond $N=500$ and PyGpPhs supports only $2d_s=2$; elsewhere, they are projected.
With $m=2d_sN$, one likelihood evaluation costs the kernel evaluation plus $m^3/3+2(\tfrac23m^3+2m^2)+4m$ FLOPs, where the linear solves are counted as LU factorizations, since PyGpPhs calls \texttt{numpy.linalg.solve}.
The training FLOPs are this cost times the number of evaluations, which is the actual count, including the final refit, where the GP-PHS was fitted, and a measured count otherwise.
Over $N$, the projection uses the median count at the largest fitted size $N=500$, i.e., $670$ evaluations.
Over the dimension, it uses the counts measured at $d_s=1$ for $N=500$, $200$, and $50$, i.e., $1001$, $916$, and $765$ evaluations, for all $d_s$, corresponding to $N=500\,d_s$ and to the variants with $40\,\%$ and $10\,\%$ of the data.
Both choices favor the GP-PHS, since the number of kernel hyperparameters grows with $d_s$ and the counts increase with $N$ in our runs.
Wall-clock times are projected analogously by timing single likelihood evaluations and multiplying by $670$, the median count at the largest fitted size.
Prediction FLOPs per query are counted for an efficient exact GP with a precomputed factorization, i.e., $\mathcal{O}(m)$ for the mean and $\mathcal{O}(m^2)$ for the covariance.
The (projected) model size is $8(m^2+2m)$\,bytes, which matches the measured $8.02\,$MB on disk at $N=500$.
\end{remark}

%%%%%%%%%%%%%%%%%%%%%%%%%%%%%%%%%%%%%%%%%%%%%%%%%%%%%%
%%%%%%%%             ADDITIONAL             %%%%%%%%%%
%%%%%%%%%%%%%%%%%%%%%%%%%%%%%%%%%%%%%%%%%%%%%%%%%%%%%%

\section{Damped and Actuated Double Pendulum}\label{app:additional_results}\label{app:additional_tasks}

The magnet oscillator and the mass--spring chains are conservative and unactuated, so they test neither the learned dissipation matrix $\boldsymbol{R}$ nor the input matrix $\boldsymbol{G}$.
We therefore evaluate the \ac{bhnn} on the damped and actuated double pendulum (Appendix~\ref{app:experiment_tasks}), whose motion is chaotic at high energies, and ask whether it recovers $\boldsymbol{R}$, $\boldsymbol{G}$, and $H$, and how long its rollouts remain accurate.
We compare against the \ac{hnn}, the \ac{node}, and the \ac{vbll}; the \ac{gpphs} is not included (Remark~\ref{rem:gp_projection}).

\paragraph{Evaluation.}
The structure is assessed by the relative errors of the learned $\boldsymbol{R}$ and $\boldsymbol{G}$, e.g., $\|\hat{\boldsymbol{R}}-\boldsymbol{R}\|_F/\|\boldsymbol{R}\|_F$, and the Hamiltonian by the \ac{nmse} of $H(\boldsymbol{x})-H(\boldsymbol{0})$ on the test states.
For the rollouts, $16$ initial states with energies (reported relative to the stable equilibrium as $E=H(\boldsymbol{x})-H(\boldsymbol{0})$) between $25$ and $60$ and $|p_i|\leq4$, whose true trajectories stay inside the state box, are integrated for $10\,$s, once unforced ($u=0$), which tests $\boldsymbol{R}$, and once forced with $u(t)=4\sin(5t)$, which keeps the motion chaotic and tests $\boldsymbol{G}$ together with $\boldsymbol{R}$.
We report the \emph{valid time} until the normalized state error, with each coordinate divided by its standard deviation in the training data, first exceeds $0.3$, in Lyapunov times $1/\lambda$ of the true system, with median largest Lyapunov exponents $\lambda=0.82\,\mathrm{s}^{-1}$ (forced) and $0.77\,\mathrm{s}^{-1}$ (unforced).
The rollout \ac{nmse} is the squared normalized error averaged over the first Lyapunov time, as the median over initial states and both scenarios.

\begin{figure}[!htb]
    \centering
    \includegraphics[width=\textwidth]{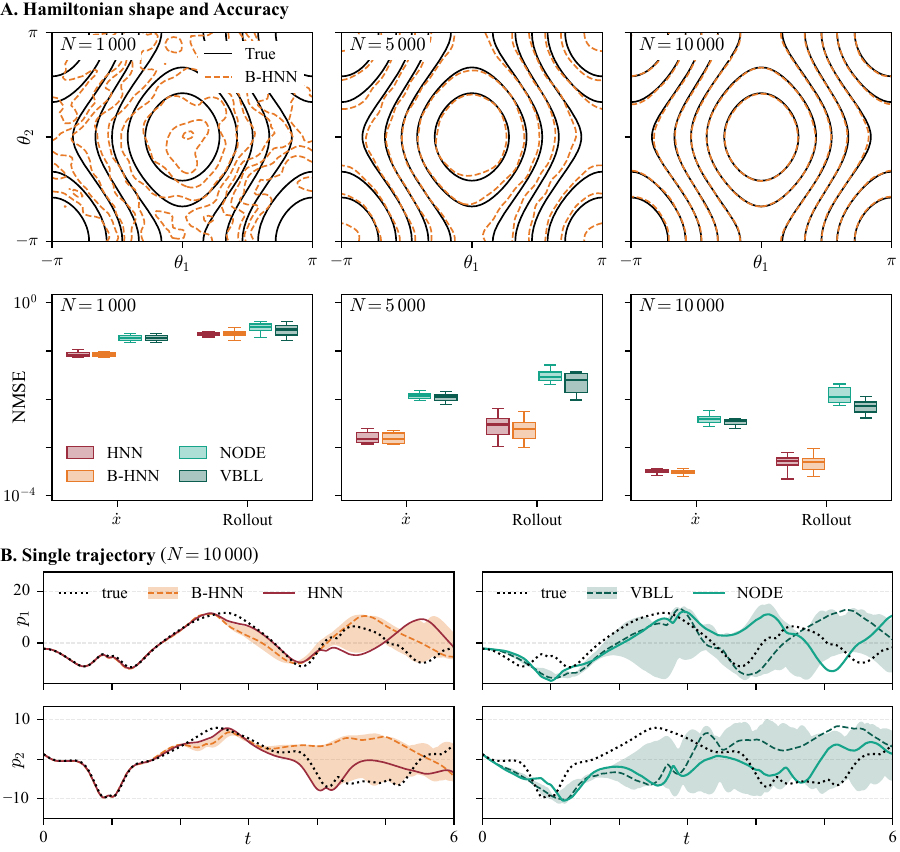}
    \caption[Hamiltonian, accuracy, and rollouts on the double pendulum]{Results on the damped and actuated double pendulum. A, top: contours of the learned Hamiltonian $H(\theta_1,\theta_2,\boldsymbol{p}=\boldsymbol{0})$ of the \ac{bhnn} against the true one for increasing dataset sizes $N$ (columns), for the first instance. A, bottom: \ac{nmse} of the predicted derivatives on noise-free test states and of the rollouts over the first Lyapunov time, over $10$ instances. B: rollout of the momenta $p_1$ (top) and $p_2$ (bottom) for one initial state in the forced scenario at $N=10^4$. The bands of the \ac{bhnn} (left) and the \ac{vbll} (right) cover $20$ rollouts with one posterior sample of the last layer each; the dashed lines are the rollouts of the posterior mean.}
    \label{fig:pendulum}
\end{figure}

\begin{table}[!htb]
    \centering
    \caption{Structure recovery of the \ac{bhnn} and valid time of the rollouts on the double pendulum. Valid times are given in Lyapunov times for the forced / free scenario. Medians over $10$ instances, each the median over the $16$ initial states.}
    \label{tab:pendulum}
    \small
    \begin{tabular}{rccccc}
        \toprule
        & \multicolumn{3}{c}{\ac{bhnn} structure} & \multicolumn{2}{c}{Valid time (Lyapunov times)} \\
        \cmidrule(lr){2-4}\cmidrule(lr){5-6}
        $N$ & $\boldsymbol{R}$ error & $\boldsymbol{G}$ error & $H$ \ac{nmse} & \ac{bhnn} & \ac{node} \\
        \midrule
        $500$                & $860\,\%$  & $53\,\%$    & $0.12$                & $0.2$ / $0.2$ & $0.2$ / $0.2$ \\
        $1\,000$             & $520\,\%$  & $23\,\%$    & $0.040$               & $0.3$ / $0.3$ & $0.3$ / $0.3$ \\
        $5\,000$             & $19\,\%$   & $1.2\,\%$   & $3.5\cdot10^{-4}$     & $1.8$ / $1.7$ & $0.8$ / $0.8$ \\
        $10\,000$            & $4.5\,\%$  & $0.41\,\%$  & $3.9\cdot10^{-5}$     & $2.5$ / $2.3$ & $1.2$ / $1.1$ \\

        \bottomrule
    \end{tabular}
\end{table}

\paragraph{Structure recovery.}
Up to $N=1000$, the structure is not identified: noise dominates the learned Hamiltonian (Fig.~\ref{fig:pendulum}A, top), and the errors of $\boldsymbol{R}$ and $\boldsymbol{G}$ remain large (Table~\ref{tab:pendulum}).
From $N=5000$ on, the learned contours approach the true ones and $\boldsymbol{G}$ is nearly recovered, but $\boldsymbol{R}$ lags behind, since the damping torques (standard deviation about $1$) are small compared with the targets $\dot{p}_i$ (about $70$).
At $N=10^4$, the learned damping coefficients of the first instance are $0.1016$ and $0.1013$ (true value $0.1$), the input matrix is $(0.0005,-0.0011,1.0036,0.0019)^\top$, and the learned Hamiltonian matches the true contours.

\paragraph{Accuracy and rollouts.}
As on the magnet oscillator, the Bayesian last layer costs no accuracy: the \ac{bhnn} and the \ac{hnn} reach almost identical errors, as do the \ac{vbll} and the \ac{node}, and the derivative \ac{nmse} of the \ac{bhnn} is $2$ to $13$ times lower than that of the \ac{node}, with the gap growing in $N$ (Fig.~\ref{fig:pendulum}A, bottom).
Up to $N=1000$, no model predicts beyond a fraction of a Lyapunov time.
From $N=5000$ on, the \ac{bhnn} rollouts remain valid about twice as long as those of the \ac{node}, $2.5$ against $1.2$ Lyapunov times at $N=10^4$ in the forced scenario, with a $22$ times lower rollout \ac{nmse}.
Consistent with the power balance (Prop.~\ref{prop:structure}), no \ac{bhnn} rollout leaves the state box at any $N$, whereas about $80\,\%$ of the \ac{node} rollouts do so at $N=500$ and $1000$.

\paragraph{Uncertainty.}
In the example rollout at $N=10^4$, the posterior mean of the \ac{bhnn} follows the true trajectory for about $2.5\,$s, and the posterior samples spread from there on, so their spread indicates when the prediction loses accuracy (Fig.~\ref{fig:pendulum}B).
The spread, however, is too narrow and widens too late, consistent with the epistemic overconfidence found in Sec.~\ref{sec:empirical_results}.
The \ac{vbll} and the \ac{node}, in contrast, deviate from the true trajectory almost instantly, and the \ac{vbll} samples spread correspondingly early.

%%%%%%%%%%%%%%%%%%%%%%%%%%%%%%%%%%%%%%%%%%%%%%%%%%%%%%
%%%%%%%%                COMP                %%%%%%%%%%
%%%%%%%%%%%%%%%%%%%%%%%%%%%%%%%%%%%%%%%%%%%%%%%%%%%%%%

\section{Computational Resources and Software}\label{app:miscellanea}

\paragraph{Computational resources.}
All experiments ran on a single desktop workstation with an AMD Ryzen~5~3600 CPU (6~cores, 12~threads) and 16\,GB of RAM. No GPU was used: \texttt{JAX} ran on its CPU backend, and the \ac{gpphs} fits ran on the CPU as well. \Cref{tab:compute} lists the wall-clock training time of every run in the campaigns behind the figures, excluding data generation, JIT compilation, evaluation and plotting. The \ac{hnn} in \cref{fig:probabilistic_energy,fig:performance_and_cost,fig:pendulum} is the \ac{bhnn} after phase~1 and has no training cost of its own. The \ac{gpphs} fits in \cref{fig:uq_characteristics} are those of \cref{fig:performance_and_cost} and are counted there. In total, training took about 41.5~hours, 43\,\% of which went to the \ac{gpphs} fits and 53\,\% to the double pendulum. Apart from the double pendulum, whose models train for $10^6$ steps and took up to 17~minutes each and where no GP-PHS could be fitted, no neural model trained for longer than 3~minutes, whereas the longest \ac{gpphs} fit took 95~minutes. Preliminary and development runs are not included.

\begin{table}[tb]
    \centering\footnotesize
    \caption{Wall-clock training time per figure on the CPU workstation, summed over all seeds and data set sizes.}
    \label{tab:compute}
    \begin{tabular}{llrrr}
        \toprule
        Figure & Model & Runs & Total [h] & Median per run [s] \\
        \midrule
        \ref{fig:probabilistic_energy} & \ac{bhnn}, \ac{node}, \ac{vbll} & 60 & 0.11 & 6 \\
        \ref{fig:uq_characteristics} & \ac{bhnn} & 120 & 0.47 & 8 \\
        \ref{fig:performance_and_cost}, over $N$ & \ac{bhnn} & 100 & 0.79 & 6 \\
        \ref{fig:performance_and_cost}, over $N$ & \ac{gpphs} & 60 & 12.34 & 239 \\
        \ref{fig:performance_and_cost}, over $d_s$ & \ac{bhnn} & 50 & 0.28 & 20 \\
        \ref{fig:performance_and_cost}, over $d_s$ & \ac{gpphs} & 40 & 6.47 & 220 \\
        \ref{fig:pendulum} & \ac{bhnn}, \ac{node}, \ac{vbll} & 120 & 22.04 & 610 \\
        \midrule
        Total & & 543 & 41.47 & \\
        \bottomrule
    \end{tabular}
\end{table}

\paragraph{Software.}
The code is written in Python~3.14. The neural models are implemented in \texttt{JAX}~0.10 (\url{https://github.com/jax-ml/jax}, License: Apache-2.0) and \texttt{Equinox}~0.13 (\url{https://github.com/patrick-kidger/equinox}, License: Apache-2.0). They are trained with \texttt{Optax}~0.2 (\url{https://github.com/google-deepmind/optax}, License: Apache-2.0) and integrated in time with \texttt{Diffrax}~0.7 (\url{https://github.com/patrick-kidger/diffrax}, License: Apache-2.0). The closed-form \ac{em} updates use \texttt{NumPy}~2.4 (\url{https://numpy.org/}, License: BSD-3-Clause). The \ac{gpphs} baseline uses \texttt{PyGpPhs} \citep{Li.2024b} (\url{https://github.com/Beckers-Lab/PyGpPhs}), which builds on \texttt{PyTorch}~2.14 (\url{https://pytorch.org/}, License: modified BSD license), \texttt{GPyTorch}~1.15 (\url{https://gpytorch.ai/}, License: MIT) and \texttt{SciPy}~1.17 (\url{https://scipy.org/}, License: BSD-3-Clause). The figures are made with \texttt{Matplotlib}~3.10 (\url{https://matplotlib.org/}, License: Matplotlib License, PSF-based).

\end{document}